\documentclass[10pt,twocolumn,letterpaper]{article}

\usepackage{cvpr}              

\newcommand{\ours}{\textsc{VideoFoundry}}

\usepackage[table]{xcolor}
\usepackage{tabularx}
\usepackage{booktabs}

\definecolor{Headerbg}{HTML}{E7ECF7}
\definecolor{Groupbg}{HTML}{EDEFF5}
\definecolor{Ownbg}{HTML}{F4F0FA}
\definecolor{Transferbg}{HTML}{DCF5E9}

\definecolor{TDGink}{HTML}{2867AC}
\definecolor{ALDink}{HTML}{8651AD}
\definecolor{ADCink}{HTML}{C27035}
\definecolor{Overallink}{HTML}{A06B16}
\definecolor{Gainink}{HTML}{168052}
\definecolor{Transferink}{HTML}{126D4B}

\ifdefined\VFSuppSetupLoaded\expandafter \fi
\let\VFSuppSetupLoaded\relax
\usepackage{titletoc,colortbl}
\ifdefined\VFPrompt\else
\ifcsname VFPrompt\endcsname\expandafter \fi
\usepackage{booktabs,tabularx}
\usepackage{tcolorbox}
\tcbuselibrary{skins,breakable,listings}
\definecolor{VFPromptInk}{HTML}{254B67}
\definecolor{VFPromptFill}{HTML}{F5F8FB}
\definecolor{VFPromptEdge}{HTML}{A5BECF}
\definecolor{VFPromptEmphasis}{HTML}{7C3F13}
\newtcblisting{VFPrompt}[1]{%
  enhanced,breakable,listing only,listing engine=listings,
  colback=VFPromptFill,colframe=VFPromptEdge,colbacktitle=VFPromptFill,coltitle=VFPromptInk,
  fonttitle=\small\sffamily\bfseries,title={#1},titlerule=0pt,
  title after break={\normalfont\footnotesize\sffamily #1 (continued)},
  boxrule=.45pt,arc=2pt,left=5pt,right=5pt,top=3pt,bottom=4pt,
  toptitle=4pt,bottomtitle=1pt,before skip=5pt,after skip=6pt,
  listing options={
    basicstyle=\footnotesize\fontencoding{T1}\fontfamily{lmtt}\selectfont,
    moredelim={[is][\bfseries\color{VFPromptEmphasis}]{(*!}{!*)}},
    columns=fullflexible,keepspaces=true,upquote=true,showstringspaces=false,
    breaklines=true,breakatwhitespace=false,breakindent=0pt,
    aboveskip=0pt,belowskip=0pt,
    literate={--}{{\sffamily\textendash}}1 {---}{{\sffamily\textemdash}}1
             {’}{{\textquoteright}}1 {‘}{{\textquoteleft}}1
             {“}{{\textquotedblleft}}1 {”}{{\textquotedblright}}1
             {–}{{\sffamily\textendash}}1 {—}{{\sffamily\textemdash}}1}}
\fi
\providecolor{vfbase}{gray}{0.93}
\providecolor{vfours}{RGB}{235,246,252}
\providecolor{vfHighlight}{RGB}{235,246,252}

\AtBeginDocument{\ifdefined\hypersetup\hypersetup{hypertexnames=false}\fi}

\titlecontents{vfsection}[1.55em]
  {\addvspace{.40em}\bfseries}
  {\contentslabel{1.55em}}{}
  {\titlerule*[.65pc]{.}\contentspage}
\titlecontents{vfsubsection}[3.7em]
  {}
  {\contentslabel{2.15em}}{}
  {\titlerule*[.65pc]{.}\contentspage}

\usepackage{booktabs}
\usepackage{multirow}
\usepackage{graphicx}
\usepackage{xcolor}
\usepackage{colortbl}
\usepackage{array,amssymb}
\usepackage{fix-cm}
\usepackage[table]{xcolor}
\definecolor{vfblue}{RGB}{0,125,190}
\definecolor{vfbase}{gray}{0.93}
\definecolor{vfours}{RGB}{235,246,252}
\definecolor{vfmuted}{gray}{0.50}

\definecolor{cvprblue}{rgb}{0.21,0.49,0.74}
\usepackage[pagebackref,breaklinks,colorlinks,allcolors=cvprblue]{hyperref}

\def\confName{CVPR}
\def\confYear{2027}

\title{
    \hspace*{4mm}
    \raisebox{-2mm}{\includegraphics[height=13mm]{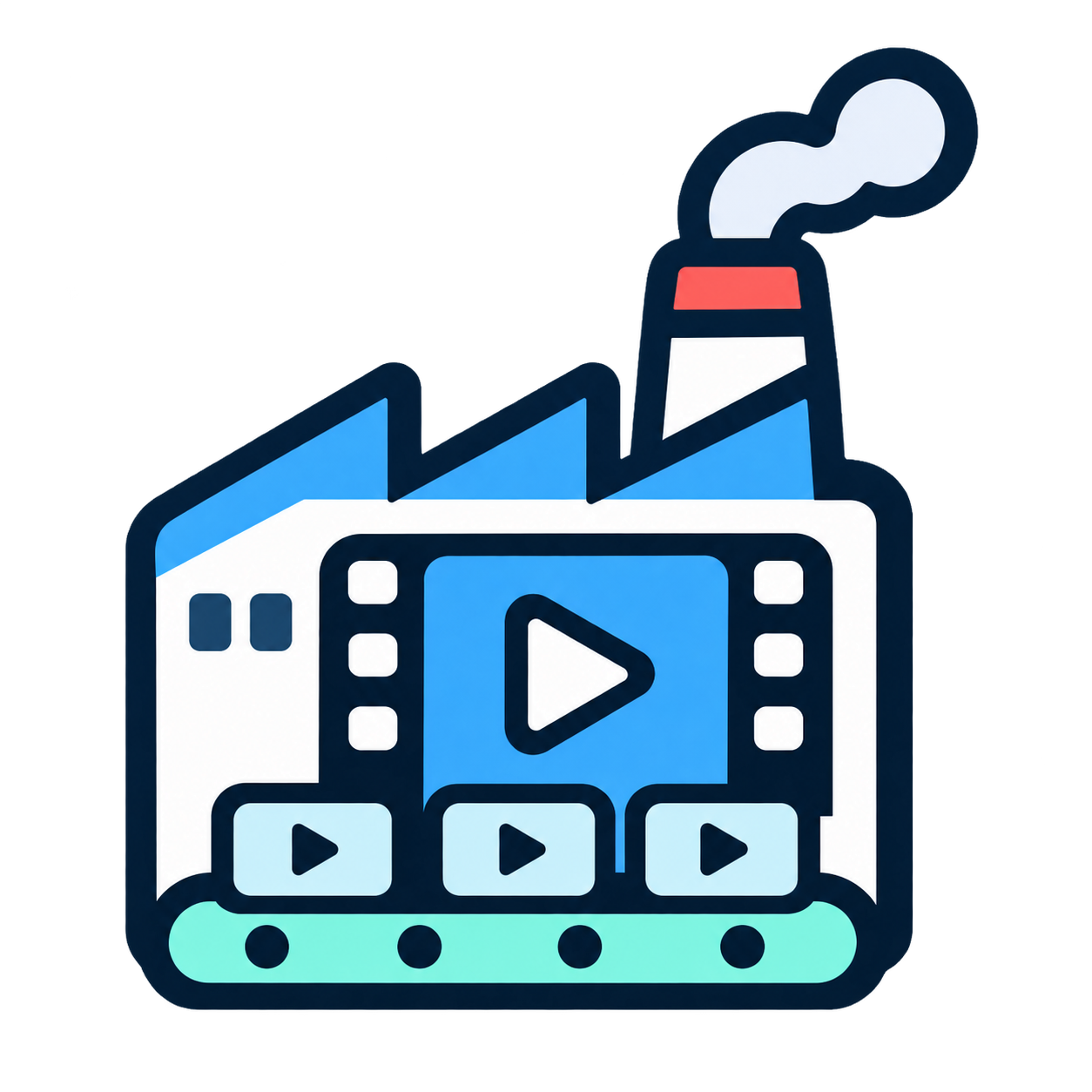}}
    \hspace{-4mm}
    \ours: A Self-Evolving Agentic Data Engine \\
    for Scalable Video Collection and Annotation
}

\author{
    Seohyun Lee$^{1*}$\quad
    Dohwan Ko$^{2*}$\quad
    Jihwan Park$^{1}$\quad
    Jinyoung Park$^{1}$\quad
    Sihyeon Kim$^{2}$\\[2pt]
    Joonmyung Choi$^{2}$\enspace
    Jaewon Chu$^{2}$\enspace
    Heera Kim$^{3}$\enspace
    Noo-ri Kim$^{3}$\enspace
    Minho Kim$^{3}$\enspace
    Hyunwoo J. Kim$^{1\dagger}$\\[5pt]
    $^{1}$KAIST
    \qquad
    $^{2}$Korea University
    \qquad
    $^{3}$Hanwha Vision\\[3pt]
    {\tt\small
    seohyunlee@kaist.ac.kr \quad
    ikodoh@korea.ac.kr \quad
    hyunwoojkim@kaist.ac.kr}\\[3pt]
    {\small
    $^{*}$Equal contribution
    \qquad
    $^{\dagger}$Corresponding author}
}

\begin{document}
\maketitle

\begin{abstract}
\par\vspace{-10pt}\noindent
    Adapting Video Large Language Models (VideoLLMs) to new domains and tasks requires large-scale training data comprising relevant videos and reliable annotations, yet manually constructing such data is labor-intensive and prohibitively expensive.
    Recent agentic pipelines automate video annotation using LLM-based agents, but typically rely on pre-collected video pools and fixed annotation policies for quality control rather than feedback from the target VideoLLM.
    To address these limitations, we propose \ours{}, a self-evolving agentic data engine that jointly automates video collection and annotation to construct domain-relevant training data for a target benchmark with minimal human intervention.
    \ours{} comprises a video collector that retrieves videos from YouTube using benchmark descriptions and a video annotator that generates annotations for the collected videos.
    The collector iteratively refines search queries based on verifier feedback, while the annotator refines annotation policies based on verifier assessments of the target VideoLLM's performance.
    Experiments with two backbone VideoLLMs on six benchmarks covering diverse domains, including robotics, medical applications, and video anomaly detection, demonstrate that \ours{} substantially improves target VideoLLM performance over agentic pipelines that rely on fixed annotation policies or pre-collected videos.
    Moreover, \ours{} outperforms human annotation by 10.9\% while being 10.3$\times$ cheaper and 6.9$\times$ faster. Our code is available at~\url{https://mlv.kaist.ac.kr/VideoFoundry/}.
\end{abstract}   
\section{Introduction}
\label{sec:introduction}

\begin{figure}[t]
    \begin{subfigure}[t]{\linewidth}
         \centering
         \includegraphics[width=\linewidth]{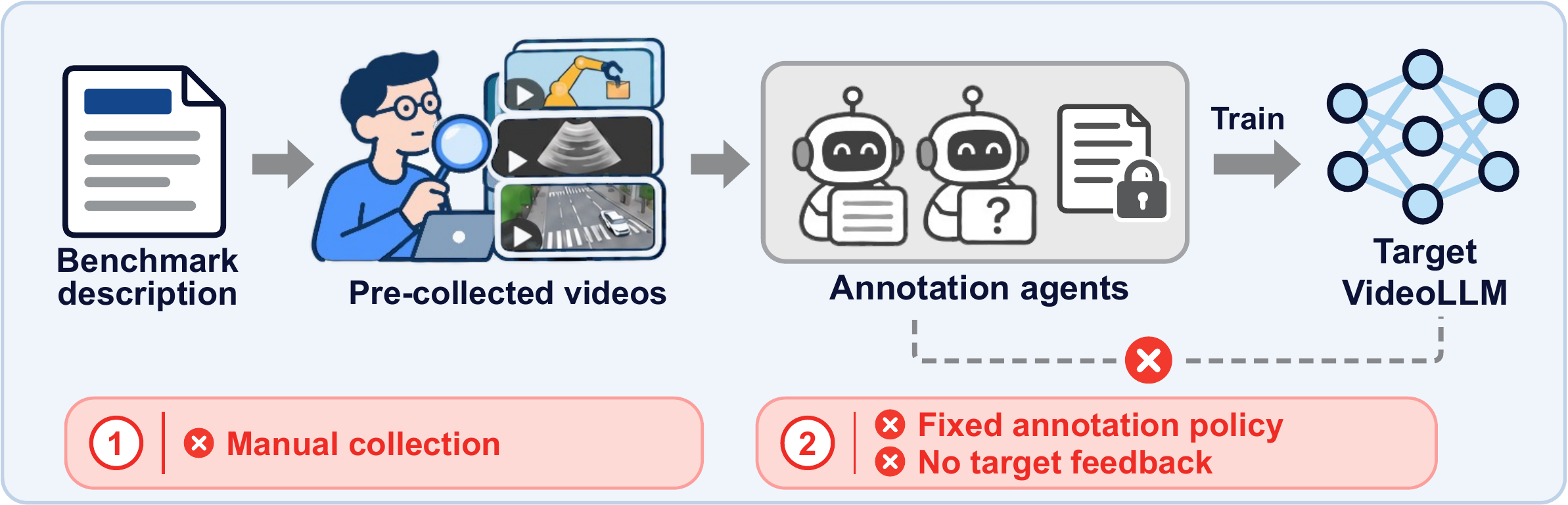}
         \caption{\textbf{Existing video annotation pipelines.}}
         \label{fig:teaser1}
    \end{subfigure}
    \begin{subfigure}[t]{\linewidth}
         \centering
         \includegraphics[width=\linewidth]{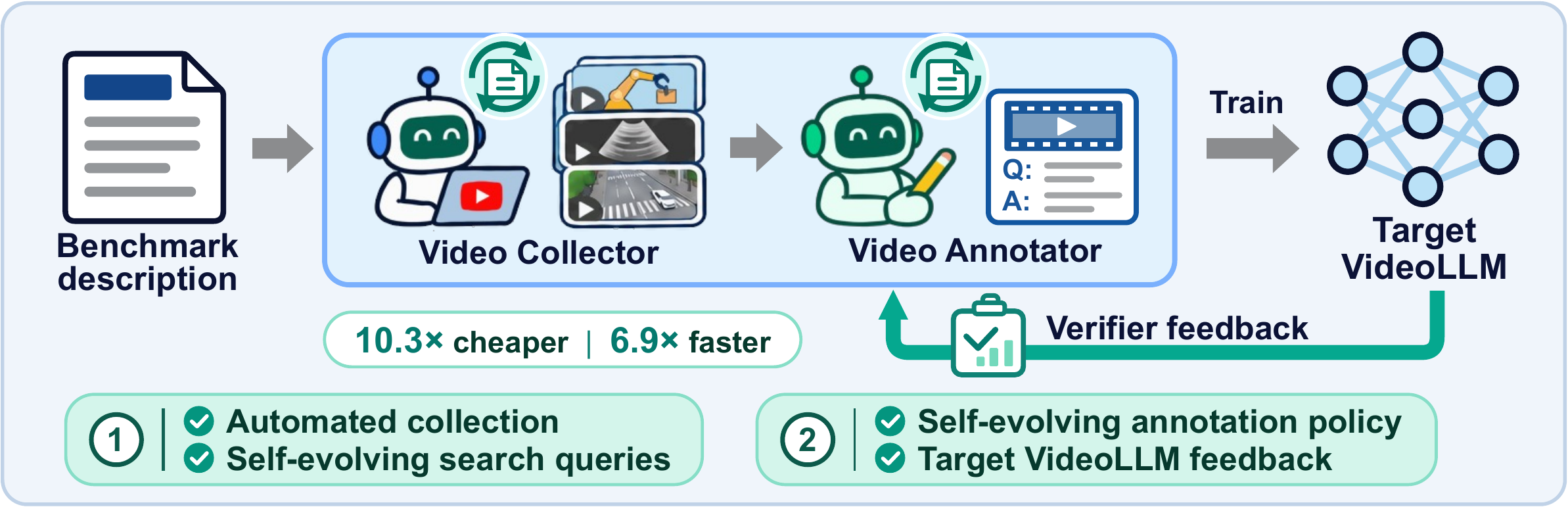}
         \caption{\textbf{\ours{} (ours).}}
         \label{fig:teaser2}
    \end{subfigure}
    \caption{
        (a) Existing pipelines apply a fixed annotation policy to manually pre-collected videos, without feedback from the target VideoLLM.
        (b) \ours's video collector retrieves YouTube videos, iteratively refining search queries via verifier feedback, and its video annotator generates QA pairs to train the target VideoLLM.
        Verifier assessments of its performance on self-collected validation videos iteratively refine the annotation policy without access to benchmark videos or ground-truth annotations.
    }
    \vspace{-2mm}
    \label{fig:teaser}
\end{figure}

Video Large Language Models (VideoLLMs) support a wide range of tasks, from describing visual content to reasoning about activities and interactions over time~\cite{qwen3_5,wang2025internvl3,li2026videochat3,ko2023large,zhang2025videollama}.
Supporting such diverse tasks and domains requires training VideoLLMs on large-scale video-text datasets comprising various videos with reliable annotations.
However, manually constructing these training datasets is labor-intensive and prohibitively expensive.
Video \emph{collection} requires searching for videos relevant to target domains ~\cite{lee2026videosearchr1} while filtering out low-quality or irrelevant content.
Video \emph{annotation} further requires manually generating question-answer pairs and identifying supporting evidence within videos that can range from seconds to hours in length.
As a result, these challenges substantially hinder the scalability of video data collection and annotation pipelines.

To reduce these costs, recent studies have adopted LLM-based agentic approaches that automate video data construction~\cite{zhang2026maven,yuan2025videorefer,ma2026omni,alam2026supermemory}.
These pipelines decompose video annotation into stages handled by specialized agents, such as captioning, question generation, and verification, often leveraging external tools to ground annotations in video content.
However, as in Fig.~\ref{fig:teaser1}, existing approaches typically assume access to pre-collected video pools, leaving video collection outside the agentic pipeline.
Moreover, annotation quality control often relies on fixed annotation policies rather than iterative refinement guided by the target VideoLLM's performance. 
As a result, adapting these pipelines to new domains still requires substantial human effort to collect relevant videos, while annotation quality remains limited by the absence of such feedback-driven refinement.

To this end, we propose \textbf{\ours}, a \emph{self-evolving} agentic data engine for scalable video \emph{collection} and \emph{annotation} that iteratively improves data construction through feedback-driven refinement.
As in Fig.~\ref{fig:teaser2}, given a target benchmark, \ours{} aims to construct domain-relevant training data to improve the target VideoLLM's performance on the benchmark.
Specifically, \ours{} comprises a video collector that retrieves videos from YouTube using benchmark descriptions (\eg, papers) and a video annotator that generates annotations for the collected videos.
To iteratively improve both stages, we introduce two complementary self-evolving mechanisms: \emph{search query evolution} for video collection and \emph{annotation policy evolution} for video annotation.
In search query evolution, the collector's verifier evaluates retrieved videos and provides feedback on their shortcomings, guiding the iterative refinement of search queries to obtain higher-quality, more domain-relevant videos.
In annotation policy evolution, the annotator's verifier evaluates responses from the target VideoLLM trained on the generated annotations and uses low-scoring cases to iteratively refine the prompt specifying the annotation procedure.
By jointly evolving video collection and annotation through their respective feedback mechanisms, \ours{} enables scalable adaptation to new domains and tasks with minimal human intervention.

We evaluate \ours{} using two backbone VideoLLMs on six benchmarks spanning diverse domains, including robotics, medical applications, and video anomaly detection.
Compared with non-evolving agentic annotation pipelines that rely on fixed annotation policies, \ours{} yields substantial improvements in target VideoLLM performance through training on its constructed video data.
To better understand these improvements, we further analyze the effectiveness of the two self-evolving mechanisms.
For search query evolution, the collector progressively refines its search queries to retrieve videos relevant to the benchmark descriptions while maintaining balanced coverage across video domains.
For annotation policy evolution, the annotator iteratively refines its prompt to improve annotation quality for cases in which the target VideoLLM frequently makes incorrect predictions.
Furthermore, \ours{} outperforms human annotation by 10.9\% while being 10.3$\times$ cheaper and 6.9$\times$ faster, and exhibits strong data scalability, with performance consistently improving as the number of training videos increases.

\noindent To sum up, our contributions are summarized as follows:
\begin{itemize}
    \item We introduce \ours, a self-evolving agentic data engine that integrates video collection and annotation to construct training data for adapting VideoLLMs to new domains and tasks with minimal human intervention.
    \item We develop two complementary self-evolving mechanisms that iteratively refine video search queries and annotation policies via the collector's verifier feedback and the target VideoLLM's performance, respectively.
    \item We demonstrate that \ours{} substantially improves target VideoLLM performance compared with agentic data construction pipelines that rely on fixed annotation policies or pre-collected videos.
\end{itemize}
\section{Related Work}
\label{sec:related}

\begin{figure*}[t]
    \centering
    \includegraphics[width=\textwidth]{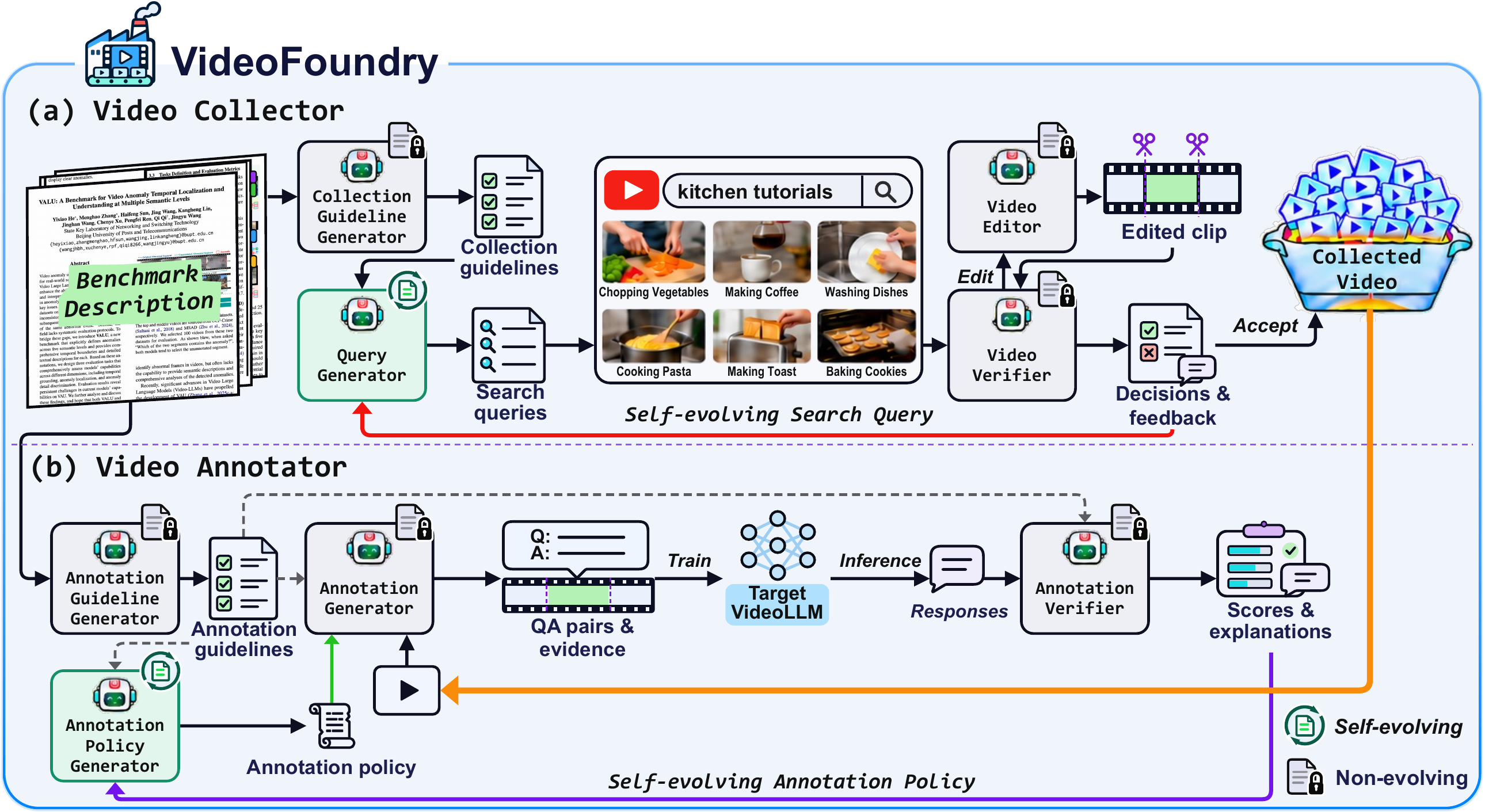}
    \caption{
        \textbf{Overview of \ours.}
        (a) From the benchmark description, the Collection Guideline Generator derives fixed guidelines, which the Query Generator turns into YouTube search queries.
        The Video Verifier filters retrieved videos and clips trimmed by the Video Editor against these guidelines, and its feedback refines subsequent queries.
        (b) The Annotation Guideline Generator derives fixed guidelines, which the Annotation Generator combines with the current policy $P_t$ to produce QA pairs with supporting evidence.
        The target VideoLLM, trained on these annotations, is evaluated on validation videos by the Annotation Verifier, whose feedback guides the Annotation Policy Generator to propose candidate policies.
        Each is evaluated likewise, and the best among them and $P_t$ is retained.
    }
    \vspace{-2mm}
    \label{fig:main}
\end{figure*}

\noindent \textbf{Video data collection and annotation.} 
VideoLLMs~\cite{li2026videochat3,team2026qwen3,wang2025internvl3,zhang2025videollama} have relied on large-scale video instruction data consisting of videos and corresponding captions or QA pairs.
Early works~\cite{maaz2024video,maaz2024videogpt+} have constructed data through human-assisted or semi-automatic pipelines, and subsequent works~\cite{chen2024sharegpt4video,zhang2024llava} have scaled annotation with proprietary models.
Recently, agentic pipelines~\cite{ma2026omni,yuan2025videorefer,zhang2026rewatch,zhang2026maven} have decomposed annotation process into multiple specialized agents.
Several works~\cite{wu2026vdcook,zhang2025vc,yan2026dataevolver} have further automated data collection, retrieving videos or images that match a target specification.
Despite their scalability, most existing methods primarily assume pre-collected video pools or control data quality with predefined rules, model judges, or human feedback~\cite{zhang2026maven,wang2026vdc,zhang2025vc}.
As a result, the constructed data is not directly optimized for the performance of the target VideoLLM.
To address these limitations, we propose a self-evolving agentic data engine that derives collection and annotation guidelines from a benchmark description and refines both stages based on feedback from a verifier and the target VideoLLM.

\noindent \textbf{Self-evolving agentic AI.}
LLM-based agents can improve through feedback without updating their weights~\cite{shinn2023reflexion,zhao2024expel,zhang2026agentic}. Automatic prompt optimization~\cite{zhou2022large,yang2024large,pryzant2023automatic,agrawal2026gepa,kim2026cepo} applies this idea by iteratively revising natural language instructions and retaining changes that improve task performance.
In data construction, feedback from a trained model can guide the synthesis of new examples for that model~\cite{wang2023let,ye2022progen,khan2025dataenvgym,zhao2023mllm,jia2026blind}. For VideoLLMs, self-training uses this feedback to generate and refine their own training data~\cite{zohar2025video,kulkarni2025videosavi}.
Student performance can also guide how examples are generated, either by informing revisions to data-generation prompts~\cite{luo2026exploring} or by providing a training signal for the generator itself~\cite{sundaram2026teaching,li2025montessori}.
Several of these methods measure improvement on text or image benchmarks~\cite{khan2025dataenvgym,zhao2023mllm,luo2026exploring}.
Here, our VideoFoundry applies this feedback loop to video annotation by training a fresh target VideoLLM on each candidate policy's annotations and scoring it on self-collected validation videos, without access to benchmark answers.
The collector likewise uses verifier feedback on accepted and rejected videos to evolve its search queries.

\section{\ours}
\label{sec:method}

\ours{} comprises two self-evolving multi-agent systems, \ie, a video collector and a video annotator.
The collector retrieves videos from YouTube, while the annotator generates annotations for the retrieved videos.
The resulting video-annotation pairs are then used to train the target VideoLLM.
See Fig.~\ref{fig:main} for overall pipeline.

\subsection{Video Collector}
\label{sec:collection}

The video collector comprises four agents, \ie, Collection Guideline Generator, Query Generator, Video Verifier, and Video Editor, which collectively retrieve videos suitable for a given benchmark.
To improve retrieval quality, the collector uses a \emph{self-evolving search query}, iteratively refining search queries based on feedback from video verification.

\noindent \textbf{Video collection guideline generation.}
The Collection Guideline Generator initializes the collection process by deriving video collection guidelines from a benchmark description (\eg, a paper).
To prevent information leakage, we retain only the parts of the paper that define the benchmark, such as task definitions, data construction procedures, QA formats, and evaluation protocols, while removing all other content, including experimental results and analyses.
From this definition, the generator identifies the target content, the visual evidence required for the tasks, and the criteria for video suitability for annotation.
These guidelines remain fixed throughout the collection process, ensuring consistent criteria for subsequent query generation, video retrieval, verification, and editing.

\noindent \textbf{Query generation and video retrieval.}
Based on these guidelines, the Query Generator generates YouTube search queries to retrieve videos relevant to the target tasks.
It initially generates $N$ queries to cover diverse sources, settings, and scenarios.
For each query, $M$ videos are retrieved from YouTube, resulting in a total of $N \times M$ candidate videos for subsequent verification.

\noindent \textbf{Video verification and editing.}
The Video Verifier evaluates the retrieved videos to determine whether each candidate contains the evidence and context required for annotation.
For videos containing potentially suitable intervals, the Video Editor extracts a continuous segment that preserves the necessary evidence and context.
The Video Verifier then reassesses the edited segments against the same collection guidelines to determine whether to accept or reject each video for annotation.


\noindent \textbf{Self-evolving search query.}
After each collection round, the Video Verifier generates feedback based on verification results and a summary of the collected videos.
Specifically, accepted videos are used to identify underrepresented content and avoid redundant retrieval, while rejected videos and their rejection reasons indicate which collection guidelines were not satisfied.
Based on the feedback, the Query Generator updates its search instructions and generates a new set of search queries for the next collection round.
The newly retrieved videos undergo the same verification process, providing feedback for further query refinement.
The collector iteratively refines search queries to autonomously retrieve diverse, domain-relevant videos that meet the collection guidelines, without human intervention.
The collected videos are then split into training and validation sets.
The training videos are used to generate annotations, while the validation videos are used to evaluate the target VideoLLM's performance and provide feedback for assessing the quality of generated annotations from Video Annotator.




\subsection{Video Annotator}
\label{sec:ann새otation}

The video annotator comprises four agents: Annotation Guideline Generator, Annotation Policy Generator, Annotation Generator, and Annotation Verifier, which collectively generate QA pairs from collected videos following an annotation policy.
The generated annotations are used to train the target VideoLLM, whose performance is subsequently evaluated on the validation videos set aside during the video collection stage.
Based on this evaluation feedback, the annotator iteratively refines its annotation policy to improve subsequent annotation steps.

\noindent \textbf{Video annotation guideline generation.}
Similar to the Collection Guideline Generator, the Annotation Guideline Generator derives annotation guidelines from benchmark descriptions.
These guidelines specify task definitions (\eg, what each question asks, when it applies, and what constitutes a correct answer) and output schemas (\eg, temporal grounding, multiple-choice QA, or open-ended QA).
The guidelines remain fixed throughout the annotation process, providing consistent criteria for subsequent annotation generation, verification, and refinement.

\noindent \textbf{Annotation policy generation and video annotation.}
Based on the annotation guidelines, the Annotation Policy Generator constructs an annotation policy that specifies strategies for generating QA pairs, such as identifying relevant visual evidence and localizing the temporal boundaries of events.
While the fixed annotation guidelines define the target tasks and output requirements, the annotation policy specifies how to perform annotation and is iteratively refined.
The initial annotation policy $P_0$ is set to ``\texttt{Annotate the video and generate QA content using the supplied definitions and schema.}''
Given a video and the current annotation policy, the Annotation Generator jointly generates QA pairs and their supporting evidence, \ie, temporal segments.
On average, 12 QA pairs are generated per video, resulting in a training dataset $\mathcal{D}^\text{tr}_{P_0}$ and a validation dataset $\mathcal{D}^\text{val}_{P_0}$.

\begin{figure}[t]
    \begin{subfigure}[t]{\linewidth}
         \centering
         \includegraphics[width=\linewidth]{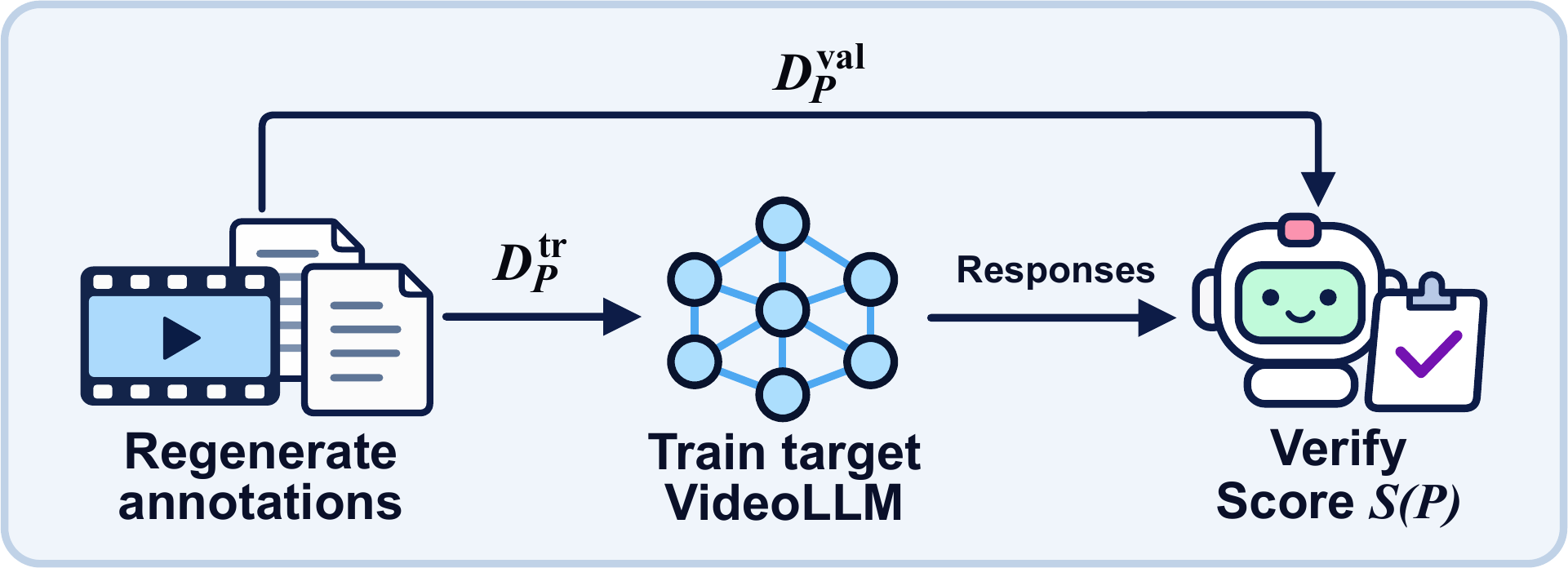}
         \caption{\textbf{Annotation policy verification.}}
         \label{fig:verification}
    \end{subfigure}
    \begin{subfigure}[t]{\linewidth}
         \centering
         \includegraphics[width=\linewidth]{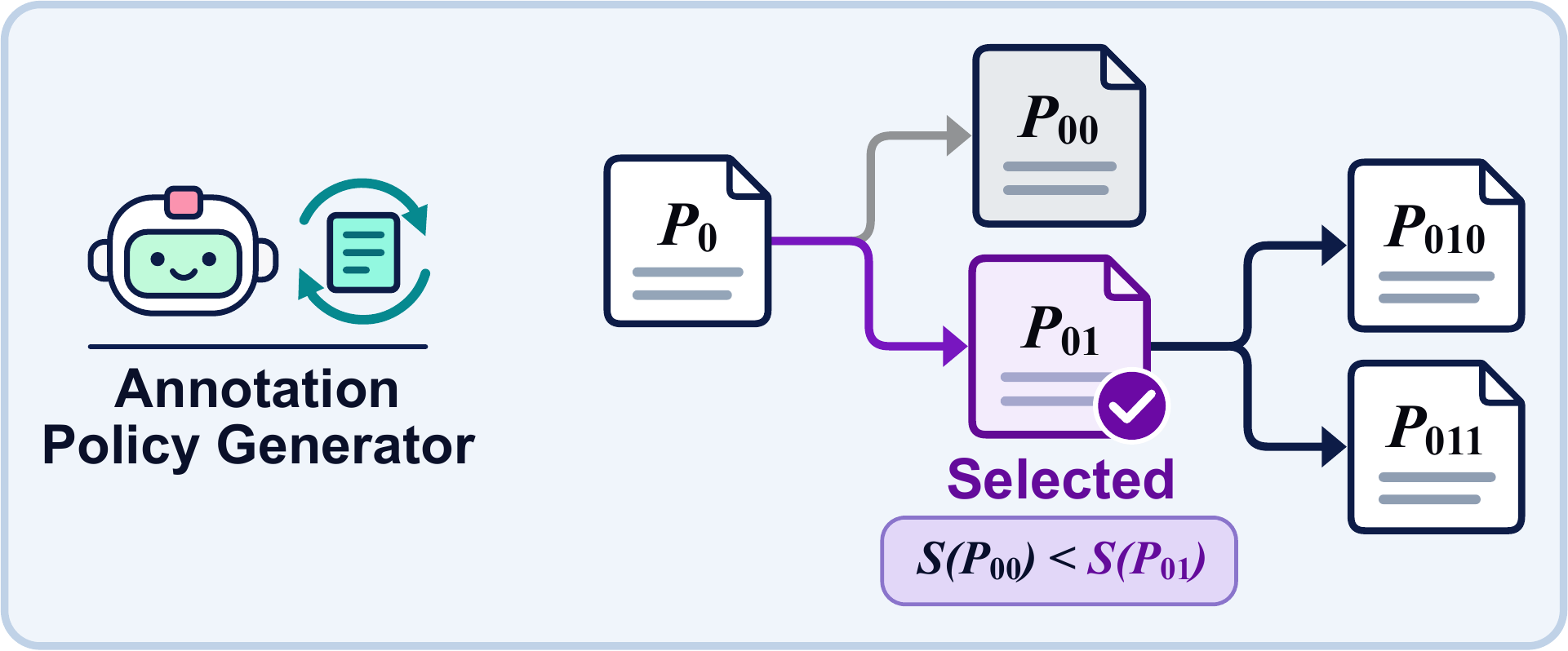}
         \caption{\textbf{Annotation policy optimization.}}
         \label{fig:optimization}
    \end{subfigure}
    \caption{
        (a) Each policy $P$ is evaluated by training a separate instance of the target VideoLLM on annotations generated under $P$ and assessing its responses on the fixed validation set, resulting in the policy score $S(P)$.
        (b) At each refinement step, the Annotation Policy Generator expands the highest-scoring retained policy into two child policies.
    }
    \label{fig:po}
    \vspace{-2mm}
\end{figure}

\noindent \textbf{Annotation verification from the target VideoLLM.}
To assess the effectiveness of an annotation policy, we evaluate the performance of the target VideoLLM trained on data generated under that policy.
Let $\mathcal{D}^\text{tr}_{P}$ and $\mathcal{D}^\text{val}_{P}$ denote the training and validation datasets generated under policy $P$, respectively.
For each policy $P$, a separate instance of the target VideoLLM is initialized from the same original pretrained checkpoint and trained on $\mathcal{D}^\text{tr}_{P}$ to answer questions about the corresponding videos using
the generated answers as supervision.
After training, the Annotation Verifier evaluates the target model's responses to the validation videos and questions in $\mathcal{D}^\text{val}_{P}$ according to task-specific evaluation criteria.
For each question, the verifier assigns a score and provides a corresponding explanation.
Specifically, each response is evaluated against one or more applicable criteria, each scored on a normalized scale of $[0,1]$ (binary for categorical criteria such as answer correctness). 
These scores are then averaged to obtain the overall policy score $S(P)$.
Since all policies are applied to the same videos and all target VideoLLMs are initialized from the same pretrained checkpoint, differences in $S(P)$ primarily reflect the effects of the annotation policy.
Based on these assessments, we select both low-scoring and successful cases to guide subsequent policy refinement.
Low-scoring cases reveal potential weaknesses in the annotation procedure, whereas successful cases highlight effective annotation strategies to preserve.
Each selected case includes the question, the target model's response, and the verifier's score and explanation.
The overall verification pipeline is illustrated in \cref{fig:verification}.

\noindent \textbf{Self-evolving annotation policy.}
We refine the annotation policy using a tree-search strategy adapted from PE2~\cite{ye2024prompt}, an automatic prompt optimization method.
At each refinement step, the Annotation Policy Generator expands the current policy into two child policies, each independently proposed using a different batch of sampled verification cases to encourage diverse revisions.
For each child policy, the generator receives the fixed annotation guidelines, the parent policy, a description of how the Annotation Generator applies the policy, and the sampled cases.
It first analyzes whether the observed failures stem from the annotation policy and then generates a complete revised policy along with its rationale.
These revisions may modify how the Annotation Generator identifies visual evidence, describes events, or constructs QA content.
Importantly, the revised instructions must remain applicable across videos while preserving the task definitions and output requirements specified in the annotation guidelines.
Each child policy $P$ is then evaluated using the verification procedure described above, resulting in its policy score $S(P)$.

Formally, we index each policy according to its lineage in the search tree, with the initial policy denoted by $P_0$ and the two children of a policy $P_s$ denoted by $P_{s0}$ and $P_{s1}$.
Let $P^{(t)}$ denote the policy retained after $t$ refinement steps, with $P^{(0)} = P_0$, and let $\mathcal{C}^{(t)}$ denote its two proposed children.
The policy for the next step is selected as
\begin{equation}
    P^{(t+1)} = \operatorname*{arg\,max}_{P \in \{P^{(t)}\} \cup \mathcal{C}^{(t)}} S(P).
    \label{eq:prompt_selection}
\end{equation}
By including the parent in the candidate set, we retain $P^{(t)}$ unless a child achieves a strictly higher validation score.
The selected policy serves as the parent for the next refinement step.
For example, if $P_{01}$ achieves the highest score among $P_0$, $P_{00}$, and $P_{01}$, it is expanded into $P_{010}$ and $P_{011}$.
If the parent is retained, it is expanded again using newly sampled verification cases.
Importantly, we keep the validation annotations fixed to those generated under the initial policy, $\mathcal{D}^\text{val}_{P_0}$, rather than regenerating them for each candidate policy.
Regenerating validation annotations could allow a policy to achieve a high score by generating questions that the target model already answers well, biasing policy selection toward easier validation questions rather than policies that improve the training data.
The overall optimization pipeline is illustrated in Fig.~\ref{fig:optimization}.

Through this iterative process, the annotation policy progressively evolves based on feedback from the target VideoLLM, with each candidate evaluated through annotation regeneration, target model training, and verification.
Notably, official benchmark answers and scores are excluded from feedback construction, policy refinement, and candidate selection, ensuring that the refinement process does not rely on such test set information.

\providecommand{\expdraft}[1]{\textcolor{violet}{#1}}

\section{Experiments}
\label{sec:experiment}


\begin{table*}[t]
\centering
\begingroup

\definecolor{vfAnomaly}{HTML}{187C75}
\definecolor{vfMedical}{HTML}{AF4974}
\definecolor{vfRobotics}{HTML}{A96B24}
\definecolor{vfGrounding}{HTML}{6262AC}
\definecolor{vfAnomalySoft}{HTML}{EFF9F6}
\definecolor{vfMedicalSoft}{HTML}{FFF1F5}
\definecolor{vfRoboticsSoft}{HTML}{FFF8EB}
\definecolor{vfGroundingSoft}{HTML}{F2F2FE}
\definecolor{vfPolicy}{HTML}{E8EDF3}
\definecolor{vfSection}{HTML}{E5E9F0}
\definecolor{vfHighlight}{HTML}{E4EEFF}
\definecolor{vfYes}{HTML}{16834F}
\definecolor{vfNo}{HTML}{BB4459}
\definecolor{vfMuted}{HTML}{8490A0}

\newcommand{\vfon}{\textcolor{vfYes}{\ensuremath{\checkmark}}}
\newcommand{\vfoff}{\textcolor{vfNo}{\ensuremath{\times}}}
\newcommand{\vfdash}{\textcolor{vfMuted}{\textemdash}}
\newcommand{\vfreddash}{\textcolor{red}{\textemdash}}

\setlength{\tabcolsep}{3.0pt}
\renewcommand{\arraystretch}{1.28}
\fontsize{8.5}{10.3}\selectfont

\resizebox{\textwidth}{!}{%
\begin{tabular}{@{}lcc
  *{5}{>{\columncolor{vfAnomalySoft}}c}
  *{5}{>{\columncolor{vfMedicalSoft}}c}
  *{3}{>{\columncolor{vfRoboticsSoft}}c}
  *{5}{>{\columncolor{vfGroundingSoft}}c}@{}}

\toprule

\multirow{3}{*}{\shortstack[l]{\textbf{Training}\\\textbf{setting}}}
  & \multicolumn{2}{c}{\cellcolor{vfPolicy}\textbf{Self-evolution}}
  & \multicolumn{5}{c}{\cellcolor{vfAnomaly}\textcolor{white}{\textbf{Anomaly}}}
  & \multicolumn{5}{c}{\cellcolor{vfMedical}\textcolor{white}{\textbf{Medical Grounding}}}
  & \multicolumn{3}{c}{\cellcolor{vfRobotics}\textcolor{white}{\textbf{Robotic Reasoning}}}
  & \multicolumn{5}{c}{\cellcolor{vfGrounding}\textcolor{white}{\textbf{Spatio-Temporal Grounding}}} \\

\cmidrule(lr){2-3}
\cmidrule(lr){4-8}
\cmidrule(lr){9-13}
\cmidrule(lr){14-16}
\cmidrule(l){17-21}

 & \multirow{2}{*}{\shortstack[c]{\textbf{Search}\\\textbf{query}}}
 & \multirow{2}{*}{\shortstack[c]{\textbf{Annotation}\\\textbf{policy}}}
 & \multicolumn{5}{c}{\cellcolor{vfAnomalySoft}\textbf{VALU}}
 & \multicolumn{2}{c}{\cellcolor{vfMedicalSoft}\textbf{ReXSonoVQA}}
 & \multicolumn{3}{c}{\cellcolor{vfMedicalSoft}\textbf{MedVidBench}}
 & \multicolumn{3}{c}{\cellcolor{vfRoboticsSoft}\textbf{RoboBench-MCQ}}
 & \multicolumn{2}{c}{\cellcolor{vfGroundingSoft}\textbf{GroundingYT}}
 & \multicolumn{3}{c}{\cellcolor{vfGroundingSoft}\textbf{V-STaR}} \\

\cmidrule(lr){4-8}
\cmidrule(lr){9-10}
\cmidrule(lr){11-13}
\cmidrule(lr){14-16}
\cmidrule(lr){17-18}
\cmidrule(l){19-21}

 & &
 & \shortstack{TDG\\mIoU}
 & \shortstack{TDG\\mR}
 & \shortstack{ALD\\mIoU}
 & \shortstack{ALD\\mR}
 & \shortstack{ADC\\Acc.}
 & Free
 & \shortstack{MCQ\\(\%)}
 & Acc.
 & mIoU
 & F1
 & Perc.
 & Aff.
 & Error
 & Acc.
 & mAP
 & \shortstack{Temporal\\mIoU}
 & \shortstack{Spatial\\mIoU}
 & \shortstack{mAM\\$\times100$} \\

\midrule


\rowcolor{vfSection}
\multicolumn{21}{@{}l}{\hspace{4pt}\strut\textbf{Qwen3.5-2B}} \\

\hspace{4pt}Zero-shot
 & \vfdash & \vfdash
 & 55.7 & 56.4 & 20.7 & 18.0 & 57.1
 & 15.5 & 24.5
 & 19.6 & 1.9 & 15.5
 & 30.6 & 28.0 & 21.5
 & 61.9 & 15.8
 & 9.9 & 1.1 & 20.9 \\

\hspace{4pt}Static engine
 & \vfoff & \vfoff
 & 64.3 & 66.7 & 41.5 & 41.8 & 47.0
 & 19.1 & 26.9
 & 19.6 & 6.6 & 17.8
 & 31.1 & 27.5 & 21.9
 & 61.8 & 39.7
 & 15.2 & 1.8 & 21.7 \\

\hspace{4pt}Self-evolving collector
 & \vfon & \vfoff
 & 65.0 & 67.7 & 54.3 & 54.9 & 48.0
 & 21.9 & 26.9
 & 20.2 & 8.5 & 22.4
 & 31.9 & 28.0 & 25.7
 & 62.6 & 40.2
 & 15.3 & 2.4 & 22.0 \\

\hspace{4pt}Self-evolving annotator
 & \vfoff & \vfon
 & 59.9 & 61.9 & 39.5 & 38.0 & 51.8
 & 19.8 & 26.1
 & 19.4 & 8.4 & 19.9
 & 31.9 & 27.8 & \textbf{28.6}
 & 62.3 & 54.3
 & 16.3 & 2.0 & 21.9 \\

\rowcolor{vfHighlight}
\hspace{4pt}\textbf{\ours}
 & \vfon & \vfon
 & \textbf{67.0} & \textbf{69.2} & \textbf{57.9} & \textbf{58.5} & \textbf{66.0}
 & \textbf{22.3} & \textbf{27.3}
 & \textbf{22.1} & \textbf{10.9} & \textbf{22.7}
 & \textbf{32.0} & \textbf{28.1} & 27.9
 & \textbf{63.2} & \textbf{56.4}
 & \textbf{20.4} & \textbf{3.3} & \textbf{24.4} \\

\midrule
\addlinespace[3pt]


\rowcolor{vfSection}
\multicolumn{21}{@{}l}{\hspace{4pt}\strut\textbf{InternVL3.5-4B}} \\

\hspace{4pt}Zero-shot
 & \vfdash & \vfdash
 & 37.0 & 35.4 & 17.9 & 15.7 & 37.1
 & 9.3 & 20.5
 & 13.4 & 3.7 & 5.2
 & 35.6 & 20.2 & 28.1
 & 53.1 & 3.9
 & 5.7 & 2.2 & 19.9 \\

\hspace{4pt}Static engine
 & \vfoff & \vfoff
 & 49.1 & 48.4 & 38.7 & 36.8 & 43.4
 & 13.6 & 18.9
 & 13.1 & 8.7 & 5.9
 & 35.5 & 23.1 & 27.8
 & 57.4 & 50.2
 & 10.0 & 4.0 & 23.7 \\

\hspace{4pt}Self-evolving collector
 & \vfon & \vfoff
 & 57.6 & 58.8 & 49.5 & 49.3 & 43.4
 & 15.1 & 18.5
 & 13.2 & \textbf{10.6} & 6.0
 & 35.3 & 22.5 & 28.8
 & 54.8 & 44.0
 & 11.8 & \textbf{4.7} & 25.0 \\

\hspace{4pt}Self-evolving annotator
 & \vfoff & \vfon
 & 55.8 & 56.7 & 40.8 & 40.0 & 46.5
 & 16.3 & 18.1
 & 13.1 & 8.8 & 5.5
 & 35.1 & \textbf{24.1} & 27.4
 & 58.0 & 52.3
 & 15.4 & 4.3 & 25.8 \\

\rowcolor{vfHighlight}
\hspace{4pt}\textbf{\ours}
 & \vfon & \vfon
 & \textbf{59.7} & \textbf{60.7} & \textbf{57.1} & \textbf{58.4} & \textbf{55.8}
 & \textbf{17.0} & \textbf{21.3}
 & \textbf{13.6} & 9.6 & \textbf{6.4}
 & \textbf{35.8} & 21.2 & \textbf{29.8}
 & \textbf{63.8} & \textbf{53.6}
 & \textbf{16.1} & 4.4 & \textbf{27.2} \\

\bottomrule

\end{tabular}%
}

\caption{
    \textbf{Results of \ours.}
    We evaluate \ours{} using two target VideoLLMs on six video benchmarks.
}
\vspace{-2mm}
\label{tab:main}

\endgroup
\end{table*}

In \cref{subsec:main_exp}, we evaluate the effectiveness of \ours{} using diverse VideoLLMs through comparisons with non-evolving baseline data engines.
In Secs.~\ref{subsec:selfevolution} and \ref{subsec:practicality}, we further conduct in-depth quantitative and qualitative analyses of \ours{}, respectively.

\noindent\textbf{Benchmarks and metrics.}
We evaluate \ours{} on six benchmarks spanning four domains: video anomaly detection (VALU~\cite{he2026valu}), medical video understanding (ReXSonoVQA~\cite{wang2026rexsonovqa} and MedVidBench~\cite{su2026medgrpo}), robotic reasoning (RoboBench-MCQ~\cite{luo2026robobench}), and spatio-temporal grounding (GroundingYT~\cite{chen2024and} and V-STaR~\cite{cheng2026v}).
We adopt benchmark-specific evaluation metrics to assess performance across these tasks.
For VALU, we report mIoU and mean recall (mR) for Temporal Description Grounding (TDG) and Anomaly Localization and Description (ALD), and accuracy for Anomaly Description Choice (ADC).
The mR is averaged over temporal IoU thresholds of 0.3, 0.5, and 0.7, while ALD evaluation focuses exclusively on temporal localization.
For ReXSonoVQA, we report multiple-choice accuracy and free-response scores (Free) which are linearly rescaled from the original 0--2 range to 0--100 for reporting.
For RoboBench-MCQ, we report macro accuracy across Perception Reasoning, Affordance Prediction, and Failure Analysis.
For V-STaR, we report temporal and spatial mIoU, and mAM, scaling the latter by 100 for reporting.
For MedVidBench, we report accuracy, mean intersection over union (mIoU), and F1 score.
For GroundingYT, we report pointing-game accuracy and mean average precision (mAP), following the official evaluation protocol.

\noindent \textbf{Baseline data engines.}
To disentangle the contributions of the two self-evolving mechanisms, we compare \ours{} against three controlled baseline data engines that selectively enable the evolution of search queries and the annotation policy. 
All engines follow the same benchmark-derived collection and annotation guidelines, differing in which feedback-driven refinement mechanisms are enabled.
Specifically, the \textit{Static engine} uses fixed initial search queries and annotation policy $P_0$, without iterative refinement.
The \textit{Self-evolving collector} refines search queries based on video verifier feedback while keeping $P_0$ fixed, whereas the \textit{Self-evolving annotator} refines the annotation policy based on target VideoLLM feedback using videos retrieved by the initial search queries.
In contrast, \ours{} jointly evolves both mechanisms.
These comparisons allow us to assess their individual contributions and complementary effects.
We additionally report the performance of the pretrained target VideoLLM without further fine-tuning \textit{Zero-shot} as a reference.

\begin{figure}[t]
    \begin{subfigure}[t]{0.49\linewidth}
         \centering
         \includegraphics[width=\linewidth]{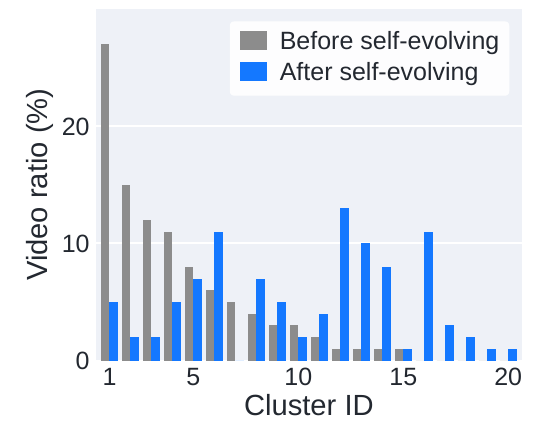}
         \caption{\textbf{Self-evolving collection.}}
         \label{fig:collection}
    \end{subfigure}
    \begin{subfigure}[t]{0.49\linewidth}
         \centering
         \includegraphics[width=\linewidth]{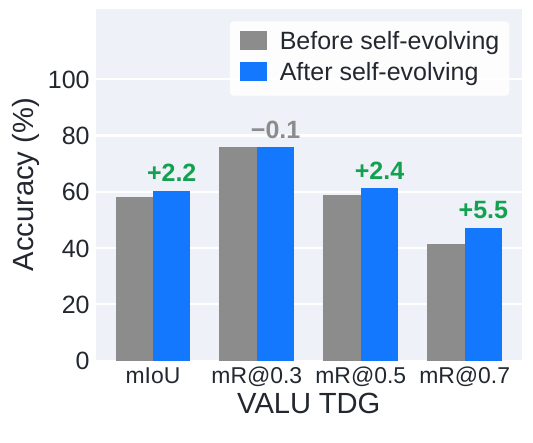}
         \caption{\textbf{Self-evolving annotation.}}
         \label{fig:annotation}
    \end{subfigure}
    \caption{
        \textbf{Analysis of self-evolving collection and annotation.}
        (a) Proportion of videos in each of the 20 shared visual clusters before and after self-evolving, with clusters sorted by their pre-evolution proportions.
        (b) VALU TDG accuracy of annotations generated by the annotation policy on test videos before and after self-evolving, evaluated directly against ground-truth intervals.
    }
    \vspace{-2mm}
    \label{fig:evolving}
\end{figure}


\noindent\textbf{Implementation details.}
To ensure fair comparisons across data construction methods, all model variants within each backbone are initialized from the same pretrained checkpoint and trained under identical settings.
For Qwen3.5-2B~\cite{qwen3_5}, we train for one epoch using LoRA with rank 8, a learning rate of $10^{-4}$, a batch size of 16, and 64 frames per training video.
For InternVL3.5-4B~\cite{wang2025internvl3}, we adopt the same training configuration with a spatial resolution of $448 \times 448$ per frame.
Evaluation inputs, decoding settings, and scoring procedures are also held fixed across data construction methods to isolate the effects of the training data.

\subsection{Main Results}
\label{subsec:main_exp}
As shown in \cref{tab:main}, \ours{} achieves the strongest overall performance by jointly evolving video collection and annotation, outperforming the pretrained model (Zero-shot) across all reported metrics and achieving the best results among the data engines in 32 of 36 backbone–metric combinations. 
The gains are particularly pronounced in temporal localization and grounding tasks. 
For instance, on Qwen3.5-2B~\cite{qwen3_5}, VALU ALD mIoU improves from 20.7 to 57.9, while GroundingYT mAP increases from 15.8 to 56.4.
Similar improvements are observed with InternVL3.5-4B~\cite{wang2025internvl3}, demonstrating the effectiveness of \ours{} across different target VideoLLMs.

To understand the benefit of jointly evolving both stages, we examine the effects of refining video collection and annotation separately.
Compared with the {Static engine}, evolving only the search queries ({Self-evolving collector}) substantially improves VALU ALD mIoU (41.5 to 54.3), whereas evolving only the annotation policy ({Self-evolving annotator}), yields larger gains in GroundingYT mAP (39.7 to 54.3) on Qwen3.5-2B. 
Jointly evolving both further improves these metrics to 57.9 and 56.4, respectively.
This advantage is also observed with InternVL3.5-4B, where VideoFoundry outperforms the stronger single-mechanism baseline on both VALU ALD mIoU (57.1 vs. 49.5) and GroundingYT mAP (53.6 vs. 52.3).
Results highlight the complementary benefits of jointly refining video collection and annotation across different target VideoLLMs.

\begin{figure*}[t]
    \centering
    \includegraphics[width=\textwidth]{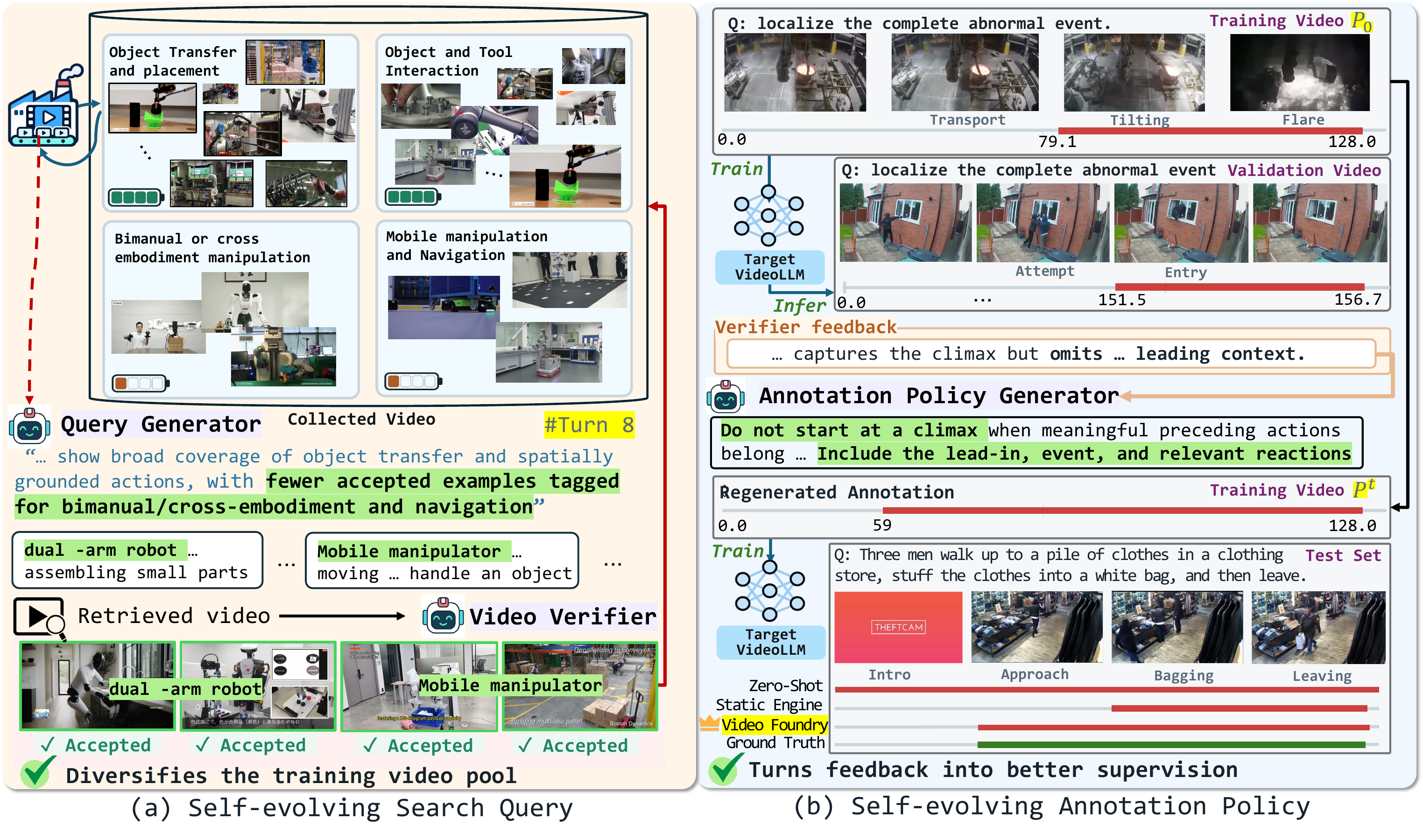}
    \caption{
        \textbf{Self-evolving search query and annotation policy.}
        (a) Video Verifier feedback guides query refinement to retrieve diverse, relevant training videos.
        (b) Annotation Verifier assessments of the target VideoLLM guide policy refinement to address model weaknesses.
    }
    \vspace{-2mm}
    \label{fig:qual}
\end{figure*}
\subsection{Analysis of Self-Evolution}
\label{subsec:selfevolution}

\noindent \textbf{Self-evolving search query.}
To assess visual diversity, we cluster the SigLIP2~\cite{tschannen2025siglip} representations of training videos using $k$-means ($k=20$), as shown in Fig.~\ref{fig:collection}.
Before evolution, 27\% of the videos belong to a single cluster and five clusters remain empty, whereas after evolution, the videos are distributed more evenly across clusters.
Fig.~\ref{fig:qual}a illustrates how verifier feedback drives this diversification.
Upon identifying bimanual or cross-embodiment manipulation and navigation as underrepresented scenarios, the Query Generator issues queries such as ``dual-arm robot assembling small parts at a workbench,'' retrieving videos that expand the coverage of these scenarios in the collected pool.

\noindent \textbf{Self-evolving annotation policy.}
Fig.~\ref{fig:annotation} evaluates annotations generated before and after policy evolution against the ground-truth intervals of VALU test videos, showing improvements of 2.2 in mIoU and 5.5 in mR@0.7.
Fig.~\ref{fig:qual}b illustrates how such improvements arise.
Under the initial policy $P_0$, the annotation of an abnormal event begins at the tilting stage (79.1\,s), omitting the preceding transport stage.
The target VideoLLM trained on these annotations exhibits a similar tendency, localizing only the entry stage of a break-in on a validation video.
Based on verifier feedback that the response ``captures the climax but omits \ldots{} its leading context,'' the Annotation Policy Generator revises the policy to include the lead-in, resulting in a regenerated annotation that begins at 59.0\,s.
On an unseen test video, the model trained on \ours{} data localizes the described theft from the approach onward, closely matching the ground truth, whereas the Static engine using $P_0$ begins at the bagging stage.
These improvements in temporal boundary localization are consistent with the larger gain observed in mR@0.7.

\begin{figure}[t]
    \begin{subfigure}[t]{0.49\linewidth}
         \centering
         \includegraphics[width=\linewidth]{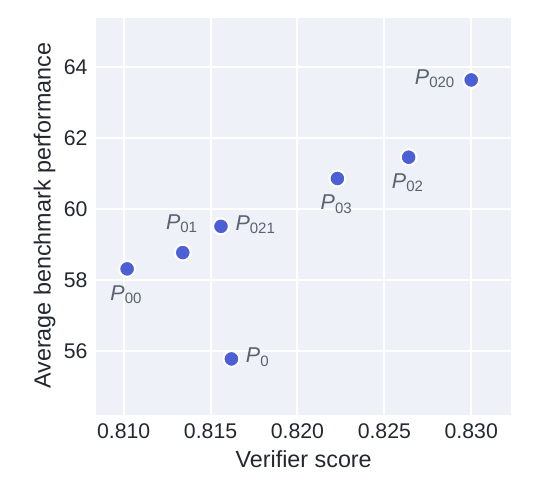}
         \caption{Verifier-benchmark correlation.}
         \label{fig:correlation}
    \end{subfigure}
    \begin{subfigure}[t]{0.49\linewidth}
         \centering
         \includegraphics[width=\linewidth]{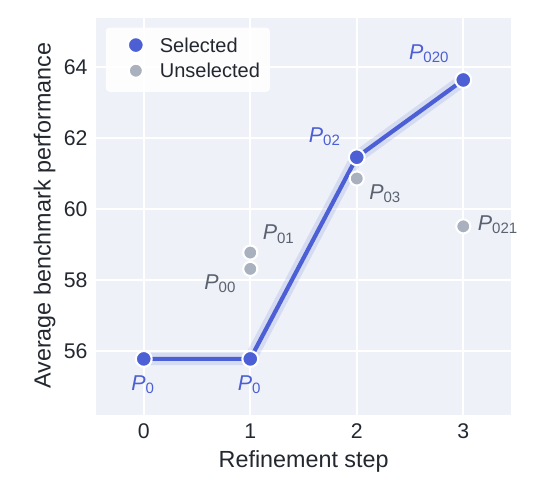}
         \caption{Performance over steps.}
         \label{fig:step}
    \end{subfigure}
    \caption{
        (a) Correlation between verifier scores and benchmark performance across all evaluated policies, and (b) benchmark performance of the selected policy over refinement steps.
    }
    \vspace{-3mm}
    \label{fig:verifier}
\end{figure}

\noindent \textbf{Reliability of verifier feedback.}
To assess whether the policy score $S(P)$ serves as a reliable proxy for target benchmark performance, we examine its correlation with the benchmark scores of all seven policies evaluated during refinement on VALU, as shown in \cref{fig:correlation}.
Despite being computed without access to benchmark answers, $S(P)$ exhibits a strong correlation with benchmark performance, achieving a Spearman correlation of $\rho = 0.79$ and a Pearson correlation of $r = 0.81$.
Notably, $P_{020}$ achieves both the highest verifier score and the highest benchmark score (63.6), indicating that selection based on $S(P)$ identifies the best-performing policy among those evaluated.
Results suggest that $S(P)$ provides a useful signal for comparing annotation policies without relying on benchmark test data.

\noindent \textbf{Effectiveness of policy refinement.}
To assess whether verifier-guided policy refinement leads to improvements in benchmark performance, we track the performance of the retained policy across refinement steps in \cref{fig:step}.
Starting from the initial policy $P_0$ (55.8), benchmark performance increases to 61.5 with $P_{02}$ at step 2 and 63.6 with $P_{020}$ at step 3, resulting in an overall gain of 7.8\%.
Moreover, the selected policies at steps 2 and 3 outperform their respective unselected siblings, $P_{03}$ (60.9) and $P_{021}$ (59.5), indicating that verifier-based policy selection is consistent with benchmark performance in both comparisons.
Overall, these results demonstrate that verifier-guided refinement progressively improves benchmark performance along the observed policy selection trajectory without relying on benchmark scores for policy selection.

\begin{figure}[t]
    \centering
    \begin{subfigure}[t]{0.49\linewidth}
         \centering
         \includegraphics[width=\linewidth]{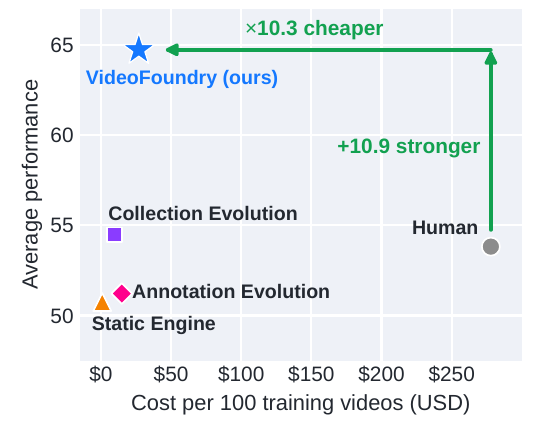}
         \caption{Cost efficiency.}
         \label{fig:cost}
    \end{subfigure}
    \hfill
    \begin{subfigure}[t]{0.48\linewidth}
         \centering
         \includegraphics[width=\linewidth]{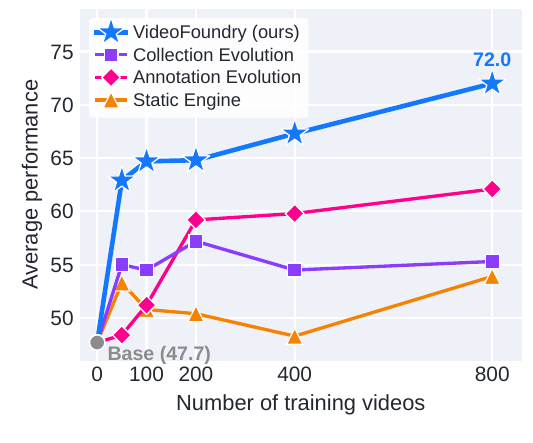}
         \caption{Data scalability.}
         \label{fig:scale}
    \end{subfigure}
    \caption{
        (a) Average performance vs data construction cost per 100 training videos. Human denotes the average performance of three human annotators.
        (b) Average performance vs the number of training videos, 0 corresponds to the pretrained base model.
    }
    \vspace{-3mm}
    \label{fig:cost_scale}
\end{figure}
\subsection{Practicality of \ours{}}
\label{subsec:practicality}
\noindent\textbf{Cost efficiency.}
\cref{fig:cost} compares the average performance and data construction cost per 100 training videos.
Human annotation costs are estimated from the recorded annotation time of three annotators at the minimum hourly wage.
\ours{} achieves a performance of 64.7 at a cost of \$27.0, outperforming human-annotated data (\$277.9) by 10.9 points at a 10.3$\times$ lower cost.
While alternative engines incur lower costs, Static Engine achieves only 50.8 at \$0.9, while Collection Evolution and Annotation Evolution reach 54.5 and 51.2 at \$9.78 and \$14.87, respectively.

\noindent\textbf{Data scalability.}
\cref{fig:scale} evaluates performance as the number of training videos increases from 50 to 800.
\ours{} consistently improves from 62.9 to 72.0, achieving a 24.3-point gain over Zero-shot (47.7).
Notably, with only 50 videos, \ours{} outperforms all competing engines trained on 800 videos, demonstrating both data efficiency and scalability.
Although Annotation Evolution improves from 48.4 to 62.1 with more training videos, it consistently underperforms \ours{} across all data scales, highlighting the benefits of jointly evolving video collection and annotation for data-efficient and scalable learning.

\begin{table}[t]
\centering
\scriptsize
\setlength{\tabcolsep}{2pt}
\renewcommand{\arraystretch}{1.17}

\begin{tabularx}{\columnwidth}{
@{}>{\raggedright\arraybackslash}X
lccccccr@{}}
\toprule

&
& \multicolumn{2}{c}{
  \textcolor{TDGink}{\bfseries TDG}}
& \multicolumn{2}{c}{
  \textcolor{ALDink}{\bfseries ALD}}
& \textcolor{ADCink}{\bfseries ADC}
& \multicolumn{2}{c}{
  \textcolor{Overallink}{\bfseries Overall}} \\

\textbf{Target} & \textbf{Data}
& mIoU & mR & mIoU & mR & Acc.
& \textbf{Avg.} & $\boldsymbol{\Delta}$ \\
\midrule

& Zero-shot
& 55.7 & 56.4 & 20.7 & 18.0 & 57.1
& 41.6 & -- \\

\rowcolor{Ownbg}
\cellcolor{white}
\multirow{-2}{*}{\textbf{Qwen3.5-2B}}
& Own
& 67.0 & 69.2 & 57.9 & 58.5 & 66.0
& 63.7
& \textcolor{Gainink}{$\uparrow$22.1} \\
\midrule

& Zero-shot
& 37.0 & 35.4 & 17.9 & 15.7 & 37.1
& 28.6 & -- \\

\rowcolor{Ownbg}
\cellcolor{white}
& Own
& 59.7 & 60.7 & 57.1 & 58.4 & 55.8
& 58.3
& \textcolor{Gainink}{$\uparrow$29.7} \\

\rowcolor{Transferbg}
\cellcolor{white}
\multirow{-3}{*}{\textbf{InternVL3.5-4B}}
& \textcolor{Transferink}{\textbf{Transfer}}
& 57.8 & 58.6 & 47.1 & 46.8 & 61.3
& 54.3 & \textcolor{Gainink}{$\uparrow$25.7} \\
\midrule

& Zero-shot
& 66.7 & 69.2 & 44.4 & 44.4 & 65.2
& 58.0 & -- \\

\rowcolor{Ownbg}
\cellcolor{white}
& Own
& 67.0 & 69.4 & 61.2 & 62.2 & 68.6
& 65.7
& \textcolor{Gainink}{$\uparrow$7.7} \\

\rowcolor{Transferbg}
\cellcolor{white}
\multirow{-3}{*}{\textbf{Qwen3.5-4B}}
& \textcolor{Transferink}{\textbf{Transfer}}
& 66.1 & 68.8 & 53.6 & 53.3 & 79.7
& 64.3 & \textcolor{Gainink}{$\uparrow$6.3} \\
\midrule

& Zero-shot
& 56.9 & 58.6 & 38.9 & 38.3 & 46.8
& 47.9 & -- \\

\rowcolor{Ownbg}
\cellcolor{white}
& Own
& 63.7 & 65.5 & 57.0 & 57.3 & 63.2
& 61.3 & \textcolor{Gainink}{$\uparrow$13.4} \\

\rowcolor{Transferbg}
\cellcolor{white}
\multirow{-3}{*}{\textbf{VideoChat3-4B}}
& \textcolor{Transferink}{\textbf{Transfer}}
& 61.4 & 62.8 & 54.5 & 54.5 & 64.1
& 59.4 & \textcolor{Gainink}{$\uparrow$11.5} \\

\bottomrule
\end{tabularx}

\caption{
    \textbf{Data transferability across target VideoLLMs.}
    We transfer the training data generated with the final annotation policy optimized for Qwen3.5-2B to other target VideoLLMs.
    Zero-shot denotes the pretrained target VideoLLM without additional training, whereas Own denotes training data constructed by \ours{} using the corresponding target VideoLLM to guide data construction.
    $\Delta$ denotes the performance gain over Zero-shot.
}
\vspace{-3mm}
\label{tab:transfer}

\end{table}

\noindent \textbf{Data transferability across target VideoLLMs.}
We investigate the cross-model transferability of data constructed by \ours{} by training different VideoLLMs on the same dataset generated using the final annotation policy optimized for Qwen3.5-2B, as in \cref{tab:transfer}.
Training on the transferred data consistently improves all three target models over their Zero-shot baselines, increasing the average score by 25.7, 6.3, and 11.5 on InternVL3.5-4B, Qwen3.5-4B, and VideoChat3-4B, respectively.
Also, the transferred data preserves most of the performance gains achieved using model-specific data, yielding improvements of 25.7 vs. 29.7 on InternVL3.5-4B and 6.3 vs. 7.7 on Qwen3.5-4B.
Results suggest the benefits of data constructed by \ours{} extend beyond the VideoLLM used for annotation policy optimization, allowing the same dataset to be reused across different VideoLLMs and model sizes without rerunning the data construction pipeline.

\vspace{-5pt}
\section{Conclusion}
\label{sec:conclusion}
\vspace{-5pt}
In this paper, we introduce \ours{}, a self-evolving agentic data engine that addresses the reliance on pre-collected videos and fixed annotation policies.
Guided by verifier feedback, the video collector iteratively refines search queries, while the video annotator updates annotation policies based on the target VideoLLM's performance on self-collected validation videos.
Together, these mechanisms enable feedback-driven data construction without benchmark labels or ground-truth annotations.
Experiments using two backbone VideoLLMs across six benchmarks demonstrate improved target model performance with substantially lower annotation cost and time.
Further analyses establish the data efficiency, scalability, and cross-model transferability of \ours{}.


\section*{LLM Usage Statement}
We used GPT and Gemini for video collection, annotation generation and verification, and policy refinement. GPT also assisted with
manuscript editing and code implementation. The research ideas, method and experimental design, and the execution and interpretation of experiments were carried out by the
authors. We reviewed the AI-assisted text and code, verified the results, and take full responsibility for the final work.

{
    \small
    \bibliographystyle{unsrt}
    \bibliography{main}

@String(CVPR= {IEEE Conf. Comput. Vis. Pattern Recog.})

@String(ECCV= {Eur. Conf. Comput. Vis.})

@String(ICLR = {Int. Conf. Learn. Represent.})

@String(AAAI = {AAAI})

@String(CVPR  = {CVPR})

@String(ECCV  = {ECCV})

@String(ICLR  = {ICLR})

@article{team2026qwen3,
  title={Qwen3. 5-omni technical report},
  author={Team, Qwen},
  journal={arXiv preprint arXiv:2604.15804},
  year={2026}
}

@misc{qwen3_5,
    title={{Qwen3.5}: Towards Native Multimodal Agents},
    author={{Qwen Team}},
    month={February},
    year={2026},
    howpublished={\url{https://qwen.ai/blog?id=qwen3.5}}
}

@article{wang2025internvl3,
  title={Internvl3. 5: Advancing open-source multimodal models in versatility, reasoning, and efficiency},
  author={Wang, Weiyun and Gao, Zhangwei and Gu, Lixin and Pu, Hengjun and Cui, Long and Wei, Xingguang and Liu, Zhaoyang and Jing, Linglin and Ye, Shenglong and Shao, Jie and others},
  journal={arXiv preprint arXiv:2508.18265},
  year={2025}
}

@inproceedings{ko2023large,
  title={Large language models are temporal and causal reasoners for video question answering},
  author={Ko, Dohwan and Lee, Ji Soo and Kang, Woo-Young and Roh, Byungseok and Kim, Hyunwoo},
  booktitle={EMNLP},
  year={2023}
}

@article{li2026videochat3,
  title={VideoChat3: Fully Open Video MLLM for Efficient and Generalist Video Understanding},
  author={Li, Xinhao and Zhu, Yuhan and Zeng, Xiangyu and Dong, Yuhao and Wu, Haoning and Zhang, Zhiqiu and Yang, Yuandong and Ma, Changlian and Zhang, Qingyu and Shi, Yansong and others},
  journal={arXiv preprint arXiv:2607.14935},
  year={2026}
}

@article{zhang2025videollama,
  title={Videollama 3: Frontier multimodal foundation models for image and video understanding},
  author={Zhang, Boqiang and Li, Kehan and Cheng, Zesen and Hu, Zhiqiang and Yuan, Yuqian and Chen, Guanzheng and Leng, Sicong and Jiang, Yuming and Zhang, Hang and Li, Xin and others},
  journal={arXiv preprint arXiv:2501.13106},
  year={2025}
}

@inproceedings{yuan2025videorefer,
  title={Videorefer suite: Advancing spatial-temporal object understanding with video llm},
  author={Yuan, Yuqian and Zhang, Hang and Li, Wentong and Cheng, Zesen and Zhang, Boqiang and Li, Long and Li, Xin and Zhao, Deli and Zhang, Wenqiao and Zhuang, Yueting and others},
  booktitle={CVPR},
  year={2025}
}

@inproceedings{ma2026omni,
  title={Omni-captioner: Data pipeline, models, and benchmark for omni detailed perception},
  author={Ma, Ziyang and Xu, Ruiyang and Xing, Zhenghao and Chu, Yunfei and Wang, Yuxuan and He, Jinzheng and Xu, Jin and Heng, Pheng-Ann and Yu, Kai and Lin, Junyang and others},
  booktitle={ICLR},
  year={2026}
}

@article{alam2026supermemory,
  title={SuperMemory-VQA: An Egocentric Visual Question-Answering Benchmark for Long-Horizon Memory},
  author={Alam, Samiul and Siam, Shakhrul Iman and Proulx, Michael J and Fort, James and Newcombe, Richard and Kim, Hyo Jin and Zhang, Mi},
  journal={arXiv preprint arXiv:2606.00825},
  year={2026}
}

@inproceedings{maaz2024video,
  title={Video-chatgpt: Towards detailed video understanding via large vision and language models},
  author={Maaz, Muhammad and Rasheed, Hanoona and Khan, Salman and Khan, Fahad},
  booktitle={ACL},
  year={2024}
}

@article{maaz2024videogpt+,
  title={Videogpt+: Integrating image and video encoders for enhanced video understanding},
  author={Maaz, Muhammad and Rasheed, Hanoona and Khan, Salman and Khan, Fahad},
  journal={arXiv preprint arXiv:2406.09418},
  year={2024}
}

@inproceedings{chen2024sharegpt4video,
  title={Sharegpt4video: Improving video understanding and generation with better captions},
  author={Chen, Lin and Wei, Xilin and Li, Jinsong and Dong, Xiaoyi and Zhang, Pan and Zang, Yuhang and Chen, Zehui and Duan, Haodong and Lin, Bin and Tang, Zhenyu and others},
  booktitle={NeurIPS},
  year={2024}
}

@article{zhang2024llava,
  title={Llava-video: Video instruction tuning with synthetic data},
  author={Zhang, Yuanhan and Wu, Jinming and Li, Wei and Li, Bo and Ma, Zejun and Liu, Ziwei and Li, Chunyuan},
  journal={arXiv preprint arXiv:2410.02713},
  year={2024}
}

@inproceedings{zhang2026rewatch,
  title={ReWatch-R1: Boosting Complex Video Reasoning in Large Vision-Language Models through Agentic Data Synthesis},
  author={Zhang, Congzhi and Wang, Zhibin and Ma, Yinchao and Peng, Jiawei and Wang, Yihan and Zhou, Qiang and Song, Jun and Zheng, Bo},
  booktitle={ICLR},
  year={2026}
}

@article{wu2026vdcook,
  title={VDCook: DIY video data cook your MLLMs},
  author={Wu, Chengwei},
  journal={arXiv preprint arXiv:2603.05539},
  year={2026}
}

@article{zhang2025vc,
  title={VC-Agent: An Interactive Agent for Customized Video Dataset Collection},
  author={Zhang, Yidan and Xu, Mutian and Hao, Yiming and Zhou, Kun and Chang, Jiahao and Liu, Xiaoqiang and Wan, Pengfei and Fu, Hongbo and Han, Xiaoguang},
  journal={arXiv preprint arXiv:2509.21291},
  year={2025}
}

@article{yan2026dataevolver,
  title={DataEvolver: Self-Evolving Multi-Agent Data Construction for Text-Rich Image Generation},
  author={Yan, Siyu and Gao, Yizhen and Wang, Yilin and Mao, Dongxing and Wang, Alex Jinpeng},
  journal={arXiv preprint arXiv:2606.31537},
  year={2026}
}

@inproceedings{wang2026vdc,
  title={Vdc-agent: When video detailed captioners evolve themselves via agentic self-reflection},
  author={Wang, Qiang and Gao, Xinyuan and He, Yuhang and Han, Jizhou and Li, Jiangyang and Dong, Songlin and Ma, Zhiheng and Gong, Yihong},
  booktitle={ECCV},
  year={2026}
}

@inproceedings{shinn2023reflexion,
  title={Reflexion: Language agents with verbal reinforcement learning},
  author={Shinn, Noah and Cassano, Federico and Gopinath, Ashwin and Narasimhan, Karthik and Yao, Shunyu},
  booktitle={NeurIPS},
  year={2023}
}

@inproceedings{zhao2024expel,
  title={Expel: Llm agents are experiential learners},
  author={Zhao, Andrew and Huang, Daniel and Xu, Quentin and Lin, Matthieu and Liu, Yong-Jin and Huang, Gao},
  booktitle={AAAI},
  year={2024}
}

@inproceedings{zhang2026agentic,
  title={Agentic context engineering: Evolving contexts for self-improving language models},
  author={Zhang, Qizheng and Hu, Changran and Upasani, Shubhangi and Ma, Boyuan and Hong, Fenglu and Kamanuru, Vamsidhar and Rainton, Jay and Wu, Chen and Ji, Mengmeng and Li, Hanchen and others},
  booktitle={ICLR},
  year={2026}
}

@article{zhou2022large,
  title={Large language models are human-level prompt engineers},
  author={Zhou, Yongchao and Muresanu, Andrei Ioan and Han, Ziwen and Paster, Keiran and Pitis, Silviu and Chan, Harris and Ba, Jimmy},
  journal={arXiv preprint arXiv:2211.01910},
  year={2022}
}

@inproceedings{yang2024large,
  title={Large language models as optimizers},
  author={Yang, Chengrun and Wang, Xuezhi and Lu, Yifeng and Liu, Hanxiao and Le, Quoc V and Zhou, Denny and Chen, Xinyun},
  booktitle={ICLR},
  year={2024}
}

@inproceedings{pryzant2023automatic,
  title={Automatic prompt optimization with “gradient descent” and beam search},
  author={Pryzant, Reid and Iter, Dan and Li, Jerry and Lee, Yin and Zhu, Chenguang and Zeng, Michael},
  booktitle={EMNLP},
  year={2023}
}

@inproceedings{agrawal2026gepa,
  title={Gepa: Reflective prompt evolution can outperform reinforcement learning},
  author={Agrawal, Lakshya A and Tan, Shangyin and Soylu, Dilara and Ziems, Noah and Khare, Rishi and Opsahl-Ong, Krista and Singhvi, Arnav and Shandilya, Herumb and Ryan, Michael J and Jiang, Meng and others},
  booktitle={ICLR},
  year={2026}
}

@inproceedings{wang2023let,
  title={Let’s synthesize step by step: Iterative dataset synthesis with large language models by extrapolating errors from small models},
  author={Wang, Ruida and Zhou, Wangchunshu and Sachan, Mrinmaya},
  booktitle={EMNLP Findings},
  year={2023}
}

@inproceedings{ye2022progen,
  title={Progen: Progressive zero-shot dataset generation via in-context feedback},
  author={Ye, Jiacheng and Gao, Jiahui and Wu, Zhiyong and Feng, Jiangtao and Yu, Tao and Kong, Lingpeng},
  booktitle={EMNLP Findings},
  year={2022}
}

@inproceedings{khan2025dataenvgym,
  title={Dataenvgym: Data generation agents in teacher environments with student feedback},
  author={Khan, Zaid and Stengel-Eskin, Elias and Cho, Jaemin and Bansal, Mohit},
  booktitle={ICLR},
  year={2025}
}

@article{zhao2023mllm,
  title={Mllm-dataengine: An iterative refinement approach for mllm},
  author={Zhao, Zhiyuan and Ouyang, Linke and Wang, Bin and Huang, Siyuan and Zhang, Pan and Dong, Xiaoyi and Wang, Jiaqi and He, Conghui},
  journal={arXiv preprint arXiv:2308.13566},
  year={2023}
}

@article{jia2026blind,
  title={From Blind Spots to Gains: Diagnostic-Driven Iterative Training for Large Multimodal Models},
  author={Jia, Hongrui and Jiang, Chaoya and Heng, Yongrui and Zhang, Shikun and Ye, Wei},
  journal={arXiv preprint arXiv:2602.22859},
  year={2026}
}

@inproceedings{zohar2025video,
  title={Video-star: Self-training enables video instruction tuning with any supervision},
  author={Zohar, Orr and Wang, Xiaohan and Bitton, Yonatan and Szpektor, Idan and Yeung, Serena},
  booktitle={ICLR},
  year={2025}
}

@inproceedings{kulkarni2025videosavi,
  title={Videosavi: Self-aligned video language models without human supervision},
  author={Kulkarni, Yogesh and Fazli, Pooyan},
  booktitle={COLM},
  year={2025}
}

@inproceedings{luo2026exploring,
  title={Exploring Autonomous Agentic Data Engineering for Model Specialization},
  author={Luo, Yujie and Ru, Xiangyuan and Zheng, Jingsheng and Wang, Jingjing and Zhu, Yuqi and Zhang, Jintian and Fang, Runnan and Xu, Kewei and Liu, Ye and Wei, Zheng and others},
  booktitle={EMNLP},
  year={2026}
}

@article{sundaram2026teaching,
  title={Teaching models to teach themselves: Reasoning at the edge of learnability},
  author={Sundaram, Shobhita and Quan, John and Kwiatkowski, Ariel and Ahuja, Kartik and Ollivier, Yann and Kempe, Julia},
  journal={arXiv preprint arXiv:2601.18778},
  year={2026}
}

@inproceedings{li2025montessori,
  title={Montessori-instruct: Generate influential training data tailored for student learning},
  author={Li, Xiaochuan and Yu, Zichun and Xiong, Chenyan},
  booktitle={ICLR},
  year={2025}
}

@inproceedings{he2026valu,
  title={VALU: A Benchmark for Video Anomaly Temporal Localization and Understanding at Multiple Semantic Levels},
  author={He, Yixiao and Zhang, Menghao and Sun, Haifeng and Wang, Jing and Lin, Kangheng and Wang, Jinghan and Xu, Chenye and Ren, Pengfei and Qi, Qi and Wang, Jingyu},
  booktitle={ACL},
  year={2026}
}

@inproceedings{wang2026rexsonovqa,
  title = 	 {ReXSonoVQA: A Video QA Benchmark for Procedure-Centric Ultrasound Understanding},
  author =       {Wang, Xucheng and Zhang, Xiaoman and Kim, Sung Eun and Pal, Ankit and Rajpurkar, Pranav},
  booktitle = 	 {CHIL},
  year = 	 {2026},
}

@inproceedings{luo2026robobench,
  title={Robobench: A comprehensive evaluation benchmark for multimodal large language models as embodied brain},
  author={Luo, Yulin and Fan, Chun-Kai and Dong, Menghang and Shi, Jiayu and Mi, Xiangju and Zhao, Mengdi and Zhang, Bo-Wen and Chi, Cheng and Liu, Jiaming and Dai, Gaole and others},
  booktitle={ECCV},
  year={2026}
}

@inproceedings{cheng2026v,
  title={V-star: Benchmarking video-llms on video spatio-temporal reasoning},
  author={Cheng, Zixu and Hu, Jian and Liu, Ziquan and Si, Chenyang and Li, Wei and Gong, Shaogang},
  booktitle={CVPR Findings},
  year={2026}
}

@inproceedings{ye2024prompt,
  title={Prompt engineering a prompt engineer},
  author={Ye, Qinyuan and Ahmed, Mohamed and Pryzant, Reid and Khani, Fereshte},
  booktitle={ACL Findings},
  year={2024}
}

@inproceedings{su2026medgrpo,
  title={Medgrpo: Multi-task reinforcement learning for heterogeneous medical video understanding},
  author={Su, Yuhao and Choudhuri, Anwesa and Gao, Zhongpai and Planche, Benjamin and Nguyen, Van Nguyen and Zheng, Meng and Shen, Yuhan and Innanje, Arun and Chen, Terrence and Elhamifar, Ehsan and others},
  booktitle={CVPR},
  year={2026}
}

@inproceedings{chen2024and,
  title={What, when, and where? self-supervised spatio-temporal grounding in untrimmed multi-action videos from narrated instructions},
  author={Chen, Brian and Shvetsova, Nina and Rouditchenko, Andrew and Kondermann, Daniel and Thomas, Samuel and Chang, Shih-Fu and Feris, Rogerio and Glass, James and Kuehne, Hilde},
  booktitle={CVPR},
  year={2024}
}

@article{tschannen2025siglip,
  title={Siglip 2: Multilingual vision-language encoders with improved semantic understanding, localization, and dense features},
  author={Tschannen, Michael and Gritsenko, Alexey and Wang, Xiao and Naeem, Muhammad Ferjad and Alabdulmohsin, Ibrahim and Parthasarathy, Nikhil and Evans, Talfan and Beyer, Lucas and Xia, Ye and Mustafa, Basil and others},
  journal={arXiv preprint arXiv:2502.14786},
  year={2025}
}

@inproceedings{zhang2026deep,
  title={Deep video discovery: Agentic search with tool use for long-form video understanding},
  author={Zhang, Xiaoyi and Jia, Zhaoyang and Guo, Zongyu and Li, Jiahao and Li, Bin and Li, Houqiang and Lu, Yan},
  booktitle={NeurIPS},
  year={2026}
}

@inproceedings{zhang2026maven,
  title={MAVEN: A Multi-stage Agentic Annotation Pipeline for Video Reasoning Tasks},
  author={Zhang, Han and Jiang, Wanting and Kornuta, Tomasz and Zheng, Tian and Murali, Vidya},
  booktitle={CVPR Workshop},
  year={2026}
}

@inproceedings{lee2026videosearchr1,
  title     = {{VideoSearch-R1}: Iterative Video Retrieval and Reasoning via Soft Query Refinement},
  author    = {Lee, Seohyun and Choi, Seoung and Ko, Dohwan and Kim, Jongha and Kim, Hyunwoo J.},
  booktitle = {ECCV},
  year      = {2026}
}

@article{kim2026cepo,
  title   = {{CEPO}: A General Framework for Improving Prompt Optimization in Multi-Agent Systems},
  author  = {Kim, Jongha and Lee, Seohyun and Chung, Jonathan Minho and Yoon, Jinsung and Kim, Hyunwoo J.},
  journal = {arXiv preprint arXiv:2610.34722},
  year    = {2026}
}
}
\clearpage
\setcounter{page}{1}
\maketitlesupplementary
\appendix

\setcounter{figure}{0}
\setcounter{table}{0}
\setcounter{equation}{0}
\renewcommand{\thefigure}{S\arabic{figure}}
\renewcommand{\thetable}{S\arabic{table}}
\renewcommand{\theequation}{S\arabic{equation}}

\startcontents[supplementary]
\begingroup
\small
\section*{Appendix Contents}
\printcontents[supplementary]{}{1}{\setcounter{tocdepth}{2}}
\endgroup

\section{Additional Dataset and Benchmark Details}
\label{sec:supp-dataset}

\subsection{Benchmarks}
\label{sec:supp-benchmarks}

For each benchmark, the Annotation Guideline Generator derives task definitions and output schemas from its description.
The Annotation Generator then uses these fixed guidelines alongside the current annotation policy to generate QA pairs from the collected videos.
Across the six benchmarks, the guidelines specify a total of 54 task types, with the breakdown for each benchmark reported in Tab.~\ref{tab:supp-retained-video-duration}.
For video anomaly detection, VALU includes Temporal Description Grounding (TDG), Anomaly Localization and Description (ALD), and Anomaly Description Choice (ADC).
The two medical video understanding benchmarks address complementary tasks: ReXSonoVQA includes multiple-choice and free-response questions about ultrasound examinations, whereas MedVidBench covers surgical procedures, skill assessment, and the localization of actions and instruments.
For robotic reasoning, RoboBench-MCQ comprises multiple-choice questions spanning Perception Reasoning, Affordance Prediction, and Failure Analysis.
For spatio-temporal grounding, GroundingYT requires localizing actions in both time and space, while V-STaR connects questions about what happened to follow-up questions about when and where the events occurred.

\subsection{Collected Videos}
\label{sec:supp-videos}

To prevent benchmark test videos from being included in the training data, we first compare each candidate video's source ID with those of all benchmark videos before downloading it and exclude any candidate with a matching ID.
To detect duplicate footage uploaded under different source IDs, we compare sampled frames from each downloaded video against benchmark video frames using perceptual hashing methods (pHash and dHash).
Videos identified as exact or near-duplicates of benchmark videos are discarded.
We also remove duplicates within the collected videos using file hashes, source IDs, and the same frame-level comparison.
From the remaining videos, we select 100 training videos per benchmark for each collection setting.
Tab.~\ref{tab:supp-retained-video-duration} reports the durations of clips.

\begin{table}[t]
\centering
\footnotesize
\setlength{\tabcolsep}{4pt}
\renewcommand{\arraystretch}{1.12}
\begin{tabularx}{\columnwidth}{Xrrr}
\toprule
\rowcolor{vfbase}
\textbf{Benchmark} & \textbf{Task types} & \textbf{Mean (s)} & \textbf{Median (s)} \\
\midrule
VALU          & 18 &  56.4 &  35.7 \\
\addlinespace[2pt]
ReXSonoVQA    &  6 & 148.6 & 135.0 \\
MedVidBench   &  8 & 209.1 & 228.0 \\
\addlinespace[2pt]
RoboBench-MCQ & 13 & 105.3 &  88.8 \\
\addlinespace[2pt]
GroundingYT   &  4 & 207.8 & 220.9 \\
V-STaR        &  5 & 205.5 & 219.9 \\
\bottomrule
\end{tabularx}
\caption{\textbf{Task types and training clip duration by benchmark.}}
\label{tab:supp-retained-video-duration}
\end{table}
\section{Additional Implementation Details}
\label{sec:supp-implementation}

\subsection{Agent Models}
\label{sec:supp-training}

We use GPT-6 Sol for both the Collection Guideline Generator and the Annotation Guideline Generator.
For video collection, we employ GPT-6 Luna for the Query Generator and Video Editor, and Gemini 3.8 Flash for the Video Verifier.
For video annotation, the Annotation Policy Generator, Annotation Generator, and Annotation Verifier all use GPT-6 Luna.
Sec.~\ref{sec:supp-policy-text} illustrates how feedback on target VideoLLM responses guides annotation policy refinement across the six benchmarks.

\subsection{Query Generation and Video Retrieval}
\label{sec:supp-collector}

In each collection round, the Query Generator generates four English search queries, each translated into 15 search languages.
For each query, we aggregate retrieval results across its translations, apply metadata-based filtering, and exclude previously seen videos.
Up to five new candidate videos per query are submitted to the Video Verifier, yielding at most 20 candidates per collection round.
From the deduplicated collection, we select 100 training videos and 50 validation videos for each benchmark.

\subsection{Human Annotation}
\label{sec:supp-cost-protocol}

For the human annotation comparison in Fig.~7(a) of the main paper, three English-proficient annotators generated the training annotations.
To ensure a consistent understanding of the benchmark tasks, we provided each annotator with the corresponding benchmark paper and conducted an approximately one-hour training session before annotation.
During the session, we reviewed the task definitions and discussed the visual evidence required for each task and the expected annotation content.

\section{Additional Experiments and Analyses}
\label{sec:supp-experiments}

\subsection{Comparison with Agentic Annotation Pipelines}
\label{sec:supp-baselines}

We compare \ours{} against two agentic annotation pipelines, Deep Video Discovery (DVD)~\cite{zhang2026deep} and MAVEN~\cite{zhang2026maven}, on VALU.
All three methods use GPT-6 Luna to generate training annotations from the same set of 100 videos retrieved by the self-evolving collector.
Both baselines are provided with the initial annotation policy $P_0$, fixed annotation guidelines, and the required output format, with their annotation policies held fixed throughout data generation.
For each method, the target VideoLLM, Qwen3.5-2B, is initialized from the same pretrained checkpoint and fine-tuned on the corresponding generated annotations using identical LoRA settings.

\noindent \textbf{Baseline adaptation.}
For DVD, we adopt its agent loop, system prompt, and tool prompts, allowing up to three tool-use turns per video.
The agent generates VALU annotations by browsing clip captions and inspecting video frames.
For MAVEN, we adopt its general-purpose prompts for video filtering, multi-scale captioning, and description synthesis.
We provide timestamped frames as input and adapt the final QA-generation prompt to produce VALU annotations from the synthesized description.
We run MAVEN's automatic pipeline without human refinement.

\noindent \textbf{Results.} 
As shown in Tab.~\ref{tab:supp-valu-annotation-baselines}, the zero-shot target VideoLLM achieves an average score of 41.6 on VALU.
Fine-tuning on annotations generated by DVD and MAVEN improves the average score to 54.5 and 56.2, respectively.
In contrast, fine-tuning on annotations generated under the evolved \ours{} policy leads to an average score of 63.7, outperforming both baselines across all five metrics.

\subsection{Ablation Study on the Annotation Generator Backbone}
To investigate whether the benefits of annotation policy refinement extend beyond knowledge distillation from a stronger model, we replace GPT-6 Luna with Qwen3.5-2B as the Annotation Generator, matching the backbone of the target VideoLLM.
We hold the training videos retrieved by the self-evolving collector fixed and fine-tune a separate Qwen3.5-2B model on annotations generated under each policy.
As shown in Tab.~\ref{tab:supp-agent-models}, verifier-guided policy refinement improves the average VALU score from 54.1 to 59.6, with particularly pronounced gains on ALD (mIoU: 41.8 to 52.6; mR: 40.4 to 52.4).
Although using GPT-6 Luna as the Annotation Generator yields a higher final average score of 63.7, the improvement observed with a shared backbone indicates that the benefits of annotation policy refinement are not solely attributable to the capabilities of a stronger Annotation Generator.

\begin{table}[t]
    \centering
    \footnotesize
    \setlength{\tabcolsep}{3pt}
    \renewcommand{\arraystretch}{1.08}
    \providecolor{vfHighlight}{RGB}{235,246,252}
    \begin{tabularx}{\columnwidth}{>{\raggedright\arraybackslash}X *{6}{r}}
        \toprule
        & \multicolumn{2}{c}{TDG}
        & \multicolumn{2}{c}{ALD}
        & ADC & \\
        \cmidrule(lr){2-3}\cmidrule(lr){4-5}
        Method & mIoU & mR & mIoU & mR & Acc. & Avg. \\
        \midrule
        Zero-shot & 55.7 & 56.4 & 20.7 & 18.0 & 57.1 & 41.6 \\
        DVD~\cite{zhang2026deep}       & 63.8 & 66.3 & 47.2 & 45.5 & 50.0 & 54.5 \\
        MAVEN~\cite{zhang2026maven}     & 60.4 & 62.0 & 48.8 & 47.8 & 62.0 & 56.2 \\
        \rowcolor{vfHighlight}
        \textbf{\ours{}}
            & \textbf{67.0} & \textbf{69.2}
            & \textbf{57.9} & \textbf{58.5}
            & \textbf{66.0} & \textbf{63.7} \\
        \bottomrule
    \end{tabularx}
    \caption{\textbf{Comparison of annotation sources on VALU.}}
    \label{tab:supp-valu-annotation-baselines}
\end{table}

\begin{table}[t]
    \centering
    \footnotesize
    \setlength{\tabcolsep}{1.5pt}
    \begin{tabular*}{\columnwidth}{@{}ll@{\extracolsep{\fill}}rrrrrr@{}}
        \toprule
        \multirow{2}{*}{\shortstack{Annotation\\Generator}}
        & \multirow{2}{*}{Policy}
        & \multicolumn{2}{c}{TDG}
        & \multicolumn{2}{c}{ALD}
        & \multirow{2}{*}{ADC}
        & \multirow{2}{*}{Avg.} \\
        \cmidrule(lr){3-4}\cmidrule(lr){5-6}
        & & mIoU & mR & mIoU & mR & Acc. & \\
        \midrule
        \midrule
        -- & Zero-shot & 55.7 & 56.4 & 20.7 & 18.0 & 57.1 & 41.6 \\
        \midrule
        \multirow{2}{*}{GPT-6 Luna}
            & Initial & 65.0 & 67.7 & 54.3 & 54.9 & 48.0 & 58.0 \\
            & Evolved & 67.0 & 69.2 & 57.9 & 58.5 & 66.0 & \textbf{63.7} \\
        \midrule
        \multirow{2}{*}{Qwen3.5-2B}
            & Initial & 65.0 & 66.7 & 41.8 & 40.4 & 56.9 & 54.1 \\
            & Evolved & 67.3 & 69.3 & 52.6 & 52.4 & 56.4 & \textbf{59.6} \\
        \bottomrule
    \end{tabular*}
    \caption{
        \textbf{Effect of the Annotation Generator backbone on VALU.}
        We compare initial and evolved annotation policies across different Annotation Generator backbones while fixing the retrieved training videos.
        The target VideoLLM is Qwen3.5-2B for all configurations.
    }
    \label{tab:supp-agent-models}
\end{table}

\begin{figure*}[p]
    \centering
    \includegraphics[width=\textwidth,height=0.9\textheight,keepaspectratio]{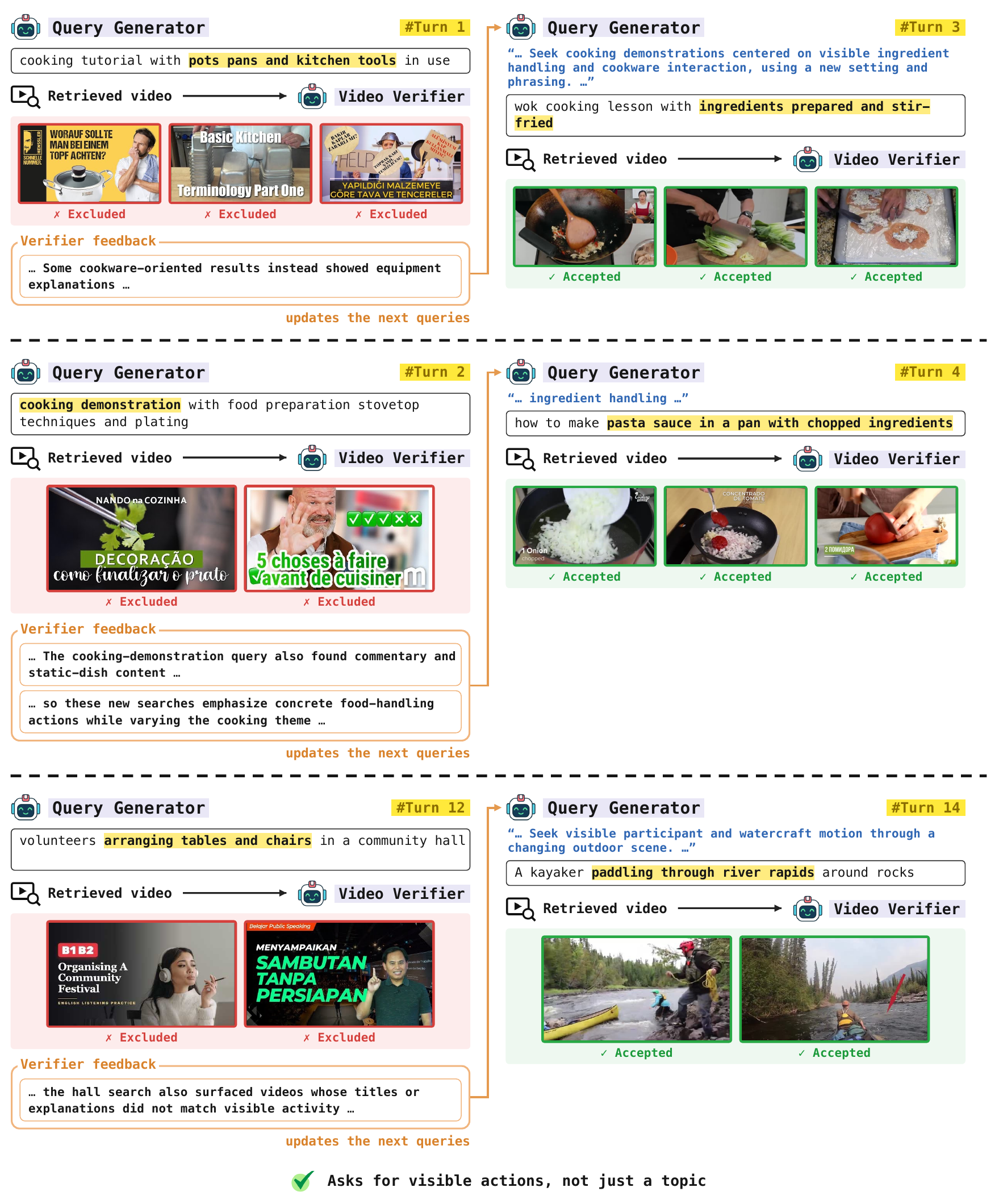}
    \caption{%
        \textbf{Search query refinement.}
        Verifier feedback makes queries more specific about which actions to look for.%
    }
    \label{fig:supp-qual1}
\end{figure*}

\begin{figure*}[p]
    \centering
    \includegraphics[width=\textwidth,height=0.9\textheight,keepaspectratio]{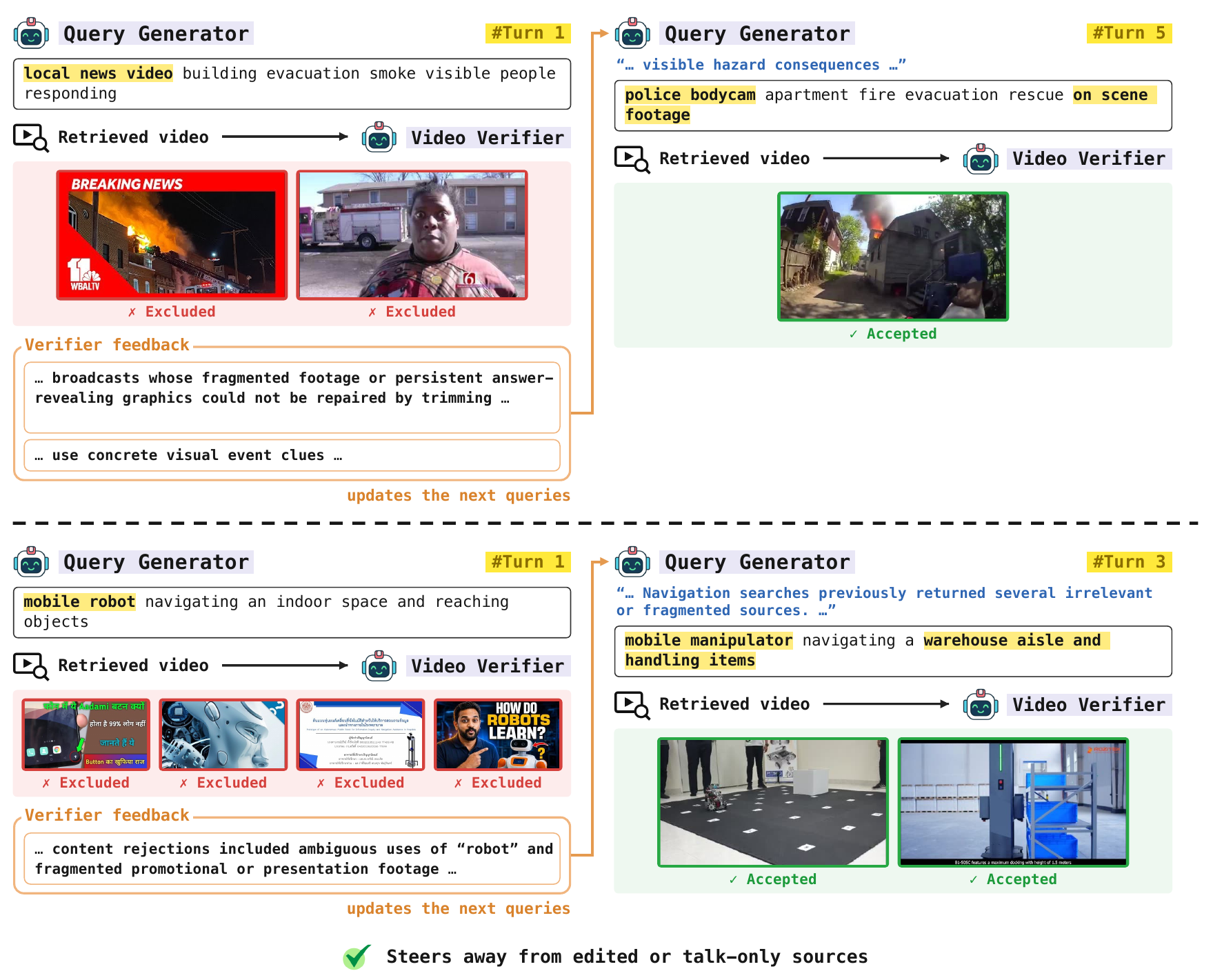}
    \caption{%
        \textbf{Search query refinement.}
        The revised queries target videos with a clear, continuous view of the action.%
    }
    \label{fig:supp-qual2}
\end{figure*}

\begin{figure*}[p]
    \centering
    \includegraphics[width=\textwidth,height=0.9\textheight,keepaspectratio]{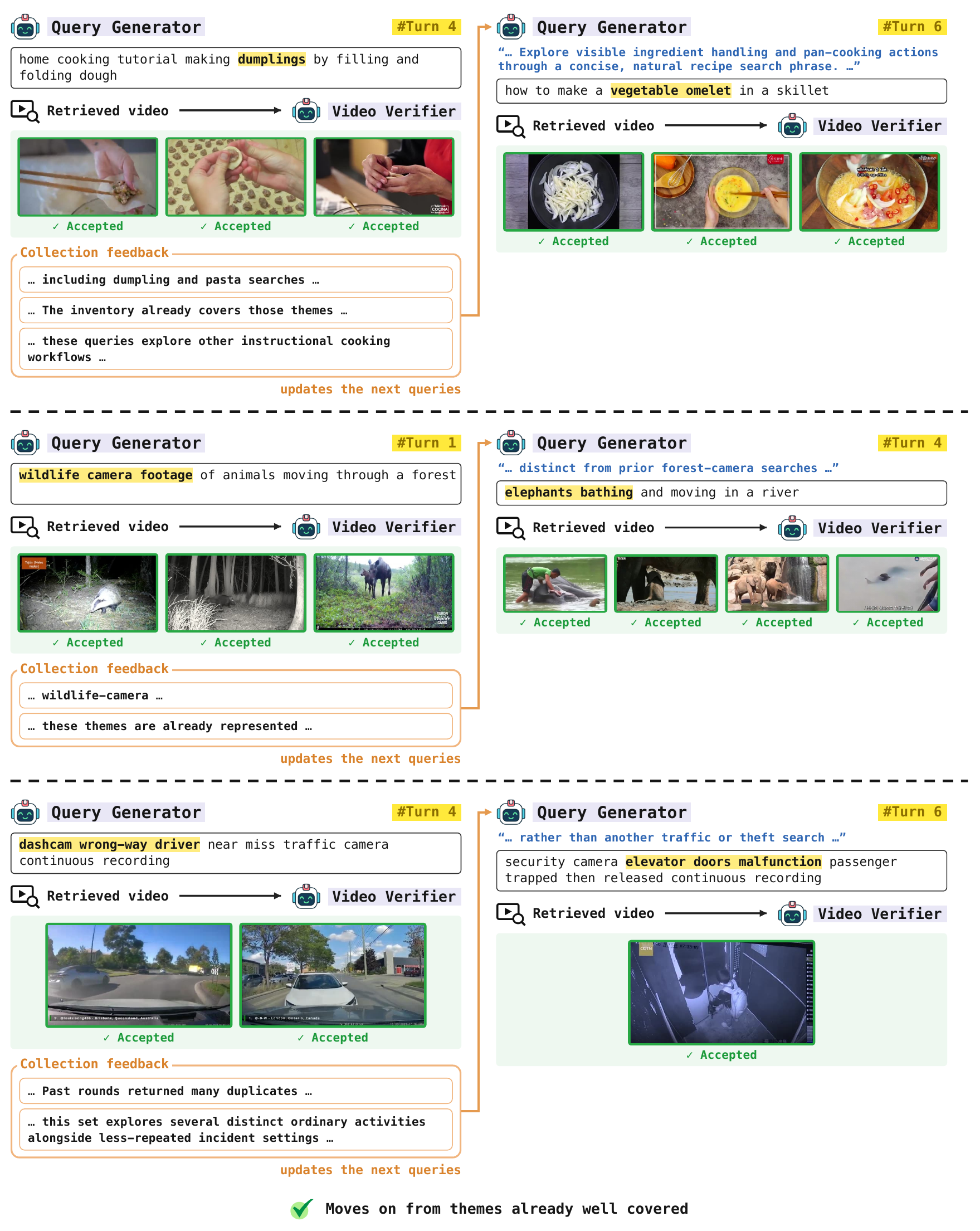}
    \caption{%
        \textbf{Search query refinement.}
        The search shifts to new topics when earlier queries keep returning similar content.%
    }
    \label{fig:supp-qual3}
\end{figure*}

\begin{figure*}[p]
    \centering
    \includegraphics[width=\textwidth,height=0.9\textheight,keepaspectratio]{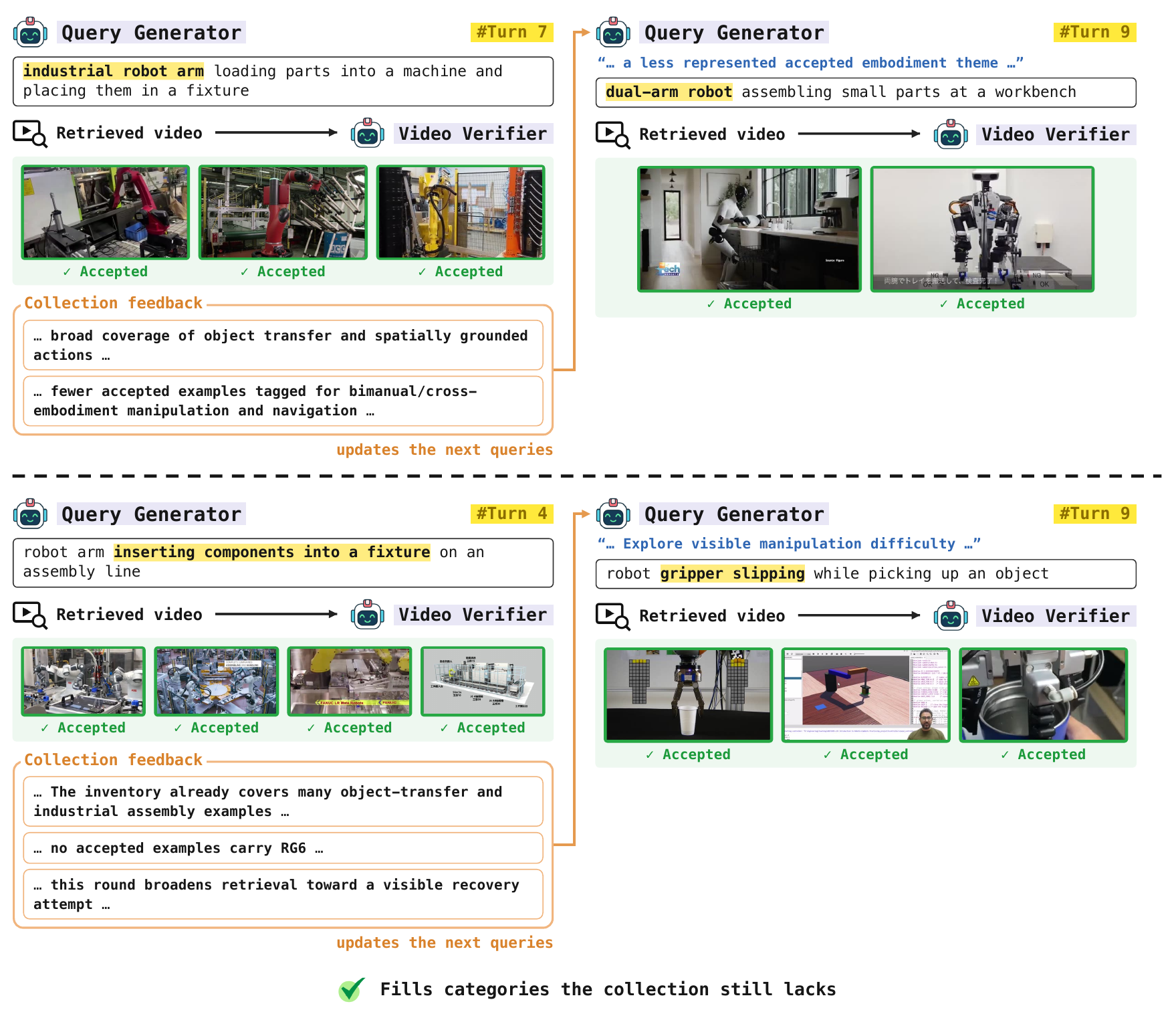}
    \caption{%
        \textbf{Search query refinement.}
        New queries target behaviors that are rare or missing from the collection.%
    }
    \label{fig:supp-qual4}
\end{figure*}

\begingroup
\definecolor{VFCardInk}{HTML}{213B50}
\definecolor{VFCardBlue}{HTML}{2F627F}
\definecolor{VFCardLabel}{HTML}{4D5962}
\definecolor{VFCardRule}{HTML}{B4C6D0}
\definecolor{VFCardHeader}{HTML}{F2F5F7}
\definecolor{VFCardRevision}{HTML}{EAF3F7}
\definecolor{VFOriginalTint}{HTML}{EEE8F7}
\definecolor{VFOriginalInk}{HTML}{59426F}
\definecolor{VFFeedbackTint}{HTML}{FFE9B9}
\definecolor{VFFeedbackInk}{HTML}{674510}
\definecolor{VFUpdateTint}{HTML}{CDEEE0}
\definecolor{VFUpdateInk}{HTML}{194F43}

\newcommand{\VFExcerptSide}[3]{%
  \begin{minipage}[t]{.444\linewidth}
    \raggedright
    {\sffamily\fontsize{7.2}{8.3}\selectfont\color{#3}#1\par}
    \vspace{1.4pt}%
    {\rmfamily\bfseries\fontsize{9.6}{10.6}\selectfont\color{#3}#2\par}
  \end{minipage}}

\newenvironment{VFExcerpt}[1]{%
  \begin{tcolorbox}[
    enhanced,bicolor,arc=2pt,outer arc=2pt,boxrule=0.45pt,boxsep=0pt,
    colframe=VFCardRule,colback=white,colbacktitle=VFCardHeader,
    colbacklower=VFCardRevision,coltitle=VFCardBlue,titlerule=0pt,
    segmentation style={draw=none},
    left=6.5pt,right=6.5pt,top=4pt,bottom=4.5pt,middle=3.5pt,
    toptitle=2pt,bottomtitle=2pt,before skip=5pt,after skip=6pt,
    fontupper=\normalfont\fontsize{9}{10.3}\selectfont,
    fontlower=\normalfont\fontsize{9}{10.3}\selectfont,
    before upper={\raggedright},before lower={\raggedright},
    fonttitle=\normalfont\sffamily\bfseries\fontsize{8}{9}\selectfont,
    title={#1}]
}{\end{tcolorbox}}

\newcommand{\VFExcerptField}[2]{%
  {\noindent\sffamily\bfseries\fontsize{7.4}{8.5}\selectfont
    \color{VFCardLabel}#1:\par}\nobreak\noindent #2\par}
\newcommand{\VFExcerptRevision}[2]{%
  \tcblower
  {\noindent\sffamily\bfseries\fontsize{7.4}{8.5}\selectfont
    \color{VFCardBlue}#1:\par}\nobreak\noindent #2\par}
\newcommand{\VFExcerptMark}[3]{%
  {\setlength{\fboxsep}{.7pt}%
   \colorbox{#1}{\color{#2}\bfseries\rule[-.25ex]{0pt}{1.5ex}#3}}}
\newcommand{\VFOriginal}[1]{\VFExcerptMark{VFOriginalTint}{VFOriginalInk}{#1}}
\newcommand{\VFFeedback}[1]{\VFExcerptMark{VFFeedbackTint}{VFFeedbackInk}{#1}}
\newcommand{\VFExcerptChange}[1]{\VFExcerptMark{VFUpdateTint}{VFUpdateInk}{#1}}

\section{Additional Qualitative Results}
\label{sec:supp-qualitative}
\label{sec:supp-prompts}

Across six benchmarks, we show how verifier feedback guides search query and annotation policy refinement in \ours{}.

\subsection{Collection Examples}
\label{sec:supp-collection-examples}
\label{sec:supp-collection-prompts}

Fig.~\ref{fig:supp-qual1}--\ref{fig:supp-qual4} illustrate how the Query Generator iteratively refines search queries based on feedback from rejected videos and underrepresented content in the collected videos.

\noindent \textbf{Adding action details to retrieve demonstrations.}
On GroundingYT, temporal grounding requires videos depicting cooking actions with identifiable start and end times. However, a search query targeting pots, pans, and kitchen tools also retrieved videos explaining cooking equipment rather than demonstrating cooking actions, while some recipe-related results contained promotional montages or synthetic imagery. Based on this feedback, the revised query explicitly targets videos showing ingredients being prepared and stir-fried in a wok, increasing the focus on observable cooking actions.

\begin{VFExcerpt}{GroundingYT}
\VFExcerptField{Previous query}{cooking tutorial with \VFOriginal{pots pans and kitchen tools} in use}
\smallskip
\VFExcerptField{Feedback}{Some cookware-oriented results instead showed \VFFeedback{equipment explanations}, while some recipe results were promotional montages or synthetic imagery.}
\VFExcerptRevision{Revised query}{wok cooking lesson with ingredients prepared and \VFExcerptChange{stir-fried}}
\end{VFExcerpt}

On RoboBench-MCQ, robotic manipulation reasoning requires videos that clearly depict how a robot moves and interacts with objects.
Earlier queries targeted scenarios such as a humanoid robot pouring tea, while some subsequent searches retrieved unrelated footage.
To address these limitations, the revised query targets a more specific manipulation sequence in which a robotic gripper aligns a component and inserts it into a fixture.

\begin{VFExcerpt}{RoboBench-MCQ}
\VFExcerptField{Previous query}{humanoid robot \VFOriginal{pouring tea} between a teapot and cups}
\smallskip
\VFExcerptField{Feedback}{The recent \VFFeedback{unrelated results} support using more explicit robot-action wording, without treating titles or query wording as evidence.}
\VFExcerptRevision{Revised query}{robot gripper aligning and \VFExcerptChange{inserting a component} into a fixture}
\end{VFExcerpt}

\noindent \textbf{Specifying the recording source to retrieve continuous footage.}
On VALU, temporally localizing an evacuation event requires continuous footage that captures the incident as it unfolds.
However, news broadcasts often switch between fragmented views of the event, making its temporal progression difficult to follow.
To address this limitation, the revised query specifically targets on-scene bodycam footage.

\begin{VFExcerpt}{VALU}
\VFExcerptField{Previous query}{\VFOriginal{local news} video building evacuation smoke visible people responding}
\smallskip
\VFExcerptField{Feedback}{compilations, and broadcasts whose \VFFeedback{fragmented footage} or persistent answer-revealing graphics could not be repaired by trimming.}
\VFExcerptRevision{Revised query}{police \VFExcerptChange{bodycam} apartment fire evacuation rescue on scene footage}
\end{VFExcerpt}

\noindent \textbf{Targeting underrepresented activities to broaden coverage.}
V-STaR requires identifying what happened in a video and localizing the event in space and time.
While earlier searches had already retrieved traffic and dance videos, object interactions and vehicle motion were underrepresented in the collection.
To broaden coverage, the Query Generator generated a new query targeting a mechanic changing a tire.
A subsequent review of the collection confirmed that tire-changing activities were among the retrieved videos.

\begin{VFExcerpt}{V-STaR}
\VFExcerptField{Previous query}{\VFOriginal{city traffic} and vehicles moving through busy intersections video}
\smallskip
\VFExcerptField{Feedback}{The previous market, dance, wildlife-camera, and city-intersection queries produced useful sources, but these themes are \VFFeedback{already represented}.}
\VFExcerptRevision{Revised query}{mechanic \VFExcerptChange{changing a tire} beside a car video}
\end{VFExcerpt}

\noindent \textbf{Targeting specific procedures to retrieve footage of ongoing examinations.}
On ReXSonoVQA, answering questions about probe maneuvers requires footage showing the ultrasound examination in progress.
The Video Verifier rejected a video retrieved by a shoulder ultrasound query because it showed an office consultation without ultrasound images.
To address this limitation, the revised search plan emphasizes verifying the visibility of continuous ultrasound acquisition and includes a query targeting a wrist examination involving movement.

\begin{VFExcerpt}{ReXSonoVQA}
\VFExcerptField{Previous query}{\VFOriginal{Shoulder ultrasound} examination with arm repositioning and probe adjustment across tendon views}
\smallskip
\VFExcerptField{Feedback}{The video contains \VFFeedback{no ultrasound image stream}, probe operation, or active ultrasound scanning sequence. It consists entirely of an in-office interview and consultation between a physician and patient.}
\VFExcerptRevision{Revised query}{Dynamic wrist ultrasound examining the median nerve \VFExcerptChange{during wrist movement}}
\end{VFExcerpt}

On MedVidBench, temporally localizing surgical steps requires footage that directly depicts the procedure.
However, a broad query targeting robotic surgery retrieved a promotional montage featuring staged equipment shots and brief demonstrations rather than continuous procedural footage.
To address this limitation, the revised query targets a specific surgical procedure, robot-assisted prostatectomy.

\begin{VFExcerpt}{MedVidBench}
\VFExcerptField{Previous query}{\VFOriginal{Robotic-assisted surgery} procedure video}
\smallskip
\VFExcerptField{Feedback}{The media is a \VFFeedback{promotional overview montage} composed of quick cinematic cutaways, staged robot preparation shots, console wide angles, and a brief non-anatomic synthetic suturing demo.}
\VFExcerptRevision{Revised query}{Robot-assisted \VFExcerptChange{prostatectomy} surgical procedure video}
\end{VFExcerpt}

\subsection{Annotation and Policy Revision Examples}
\label{sec:supp-annotation-examples}
\label{sec:supp-annotation-prompts}
\label{sec:supp-policy-text}
Fig.~\ref{fig:supp-aqual1}--\ref{fig:supp-aqual4} illustrate how verifier feedback on the target VideoLLM's validation responses guides annotation policy refinement and how the resulting policies produce different annotations for the same training videos.

\noindent \textbf{Spatial grounding of an interaction.}
In a GroundingYT validation clip, a cook dispenses a mixture from a piping bag into a steaming pot.
The question requires localizing the action with a point and a bounding box in the frame at 239.72~s.
The predicted bounding box partially covers the piping bag but fails to include the nozzle where the mixture enters the pot.

\begin{VFExcerpt}{GroundingYT}
\VFExcerptField{Target VideoLLM response}{{\ttfamily\fontsize{8}{9.5}\selectfont\textbraceleft{}"point\_x":235,\allowbreak{}"point\_y":150,\allowbreak{}"box":\VFOriginal{[180,0,300,200]}\textbraceright{}}}
\smallskip
\VFExcerptField{Feedback}{The box covers part of the bag's upper body, but \VFFeedback{misses the nozzle} and dispensing area near the bottom center, so it poorly localizes the queried action.}
\VFExcerptRevision{Revised annotation policy}{Draw the region tightly around the \VFExcerptChange{action evidence}, not merely a nearby object or a broad part of the scene.}
\end{VFExcerpt}

\noindent \textbf{Temporal boundaries of an action.}
In a RoboBench-MCQ clip, a gripper lowers a bag into an open container before releasing it.
The question requires identifying the temporal interval corresponding to the lowering action.
However, the displayed prediction selects an interval corresponding to the subsequent release rather than the lowering action.

\begin{VFExcerpt}{RoboBench-MCQ}
\VFExcerptField{Target VideoLLM response}{Approximately \VFOriginal{8--10 seconds}}
\smallskip
\VFExcerptField{Feedback}{The bag is lowered toward and into the open container from approximately 5--8 seconds. The 8--10 second interval mostly shows the bag settling and the \VFFeedback{gripper releasing it}.}
\VFExcerptRevision{Revised annotation policy}{Do not confuse a later settling, \VFExcerptChange{release}, or continued state with the queried action.}
\end{VFExcerpt}

In the MedVidBench example, the question requires temporally localizing the insertion of a nasogastric tube.
However, the predicted interval captures the preparation preceding insertion rather than the insertion itself.
This mismatch motivates the instruction to verify that the proposed temporal interval corresponds to the specified action.

\begin{VFExcerpt}{MedVidBench}
\VFExcerptField{Target VideoLLM response}{From \VFOriginal{\textless{}25 seconds\textgreater{} to \textless{}35 seconds\textgreater{}}.}
\smallskip
\VFExcerptField{Feedback}{The submitted interval (25--35 s) shows \VFFeedback{nasal assessment/preparation}, not insertion. The visible insertion occurs later, approximately 96--136 s, so the submitted interval does not meaningfully overlap the target action.}
\VFExcerptRevision{Revised annotation policy}{Check the clip timeline across its full span and confirm that each proposed interval overlaps \VFExcerptChange{visible evidence} of the named action}
\end{VFExcerpt}

The V-STaR question requires temporally localizing an action in which two men carry a pink container toward a truck and load it inside.
However, the predicted interval captures only the middle portion of the sequence, omitting part of the approach and the moment the container enters the truck.

\begin{VFExcerpt}{V-STaR}
\VFExcerptField{Target VideoLLM response}{\VFOriginal{[15,21]}}
\smallskip
\VFExcerptField{Feedback}{The two men are carrying the container toward the truck by about 12 seconds, and it is inside \VFFeedback{by about 26 seconds}.}
\VFExcerptRevision{Revised annotation policy}{Set the target interval to cover the full described action: check its \VFExcerptChange{onset and completion} in the video, and ensure the question does not imply a broader or narrower event than the target.}
\end{VFExcerpt}

\noindent \textbf{Distinguishing participant roles in interactions.}
In one of the ten VALU validation cases selected for policy refinement, the question asks which option best describes the abnormal behavior in the clip.
Two options depict the same individuals at a railing but differ in which individual forces the other over it.
The model incorrectly selects the option that reverses the participants' roles.

\begin{VFExcerpt}{VALU}
\VFExcerptField{Target VideoLLM response}{The \VFOriginal{man in dark clothing} pulls the person in the light shirt over the railing.}
\smallskip
\VFExcerptField{Feedback}{The \VFFeedback{person in the light shirt} appears to force the man in dark clothing backward over the railing, which matches option C, not A.}
\VFExcerptRevision{Revised annotation policy}{check every descriptive option claim by claim against those facts, including \VFExcerptChange{subject, action, direction}, sequence, and outcome.}
\end{VFExcerpt}

In the ReXSonoVQA example, the question asks the model to identify the visible phase of an ultrasound examination and explain its purpose or the subsequent step.
Although the clip depicts a pelvic examination, the model incorrectly describes a pancreatic examination.
To address this mismatch, the revised instruction emphasizes linking the observed examination step to its clinical purpose.

\begin{VFExcerpt}{ReXSonoVQA}
\VFExcerptField{Target VideoLLM response}{This is an endoscopic ultrasound (EUS) survey of the \VFOriginal{pancreas}.}
\smallskip
\VFExcerptField{Feedback}{The answer identifies the examination as an EUS pancreas survey, but the clip shows a \VFFeedback{transvaginal pelvic examination} progressing through uterine and ovarian views.}
\VFExcerptRevision{Revised annotation policy}{the current protocol phase or step with its \VFExcerptChange{broader workflow objective} or next logical step.}
\end{VFExcerpt}

\endgroup
\clearpage

\clearpage

\clearpage

\clearpage

\clearpage
\begin{figure*}[p]
    \centering
    \includegraphics[width=\textwidth,height=0.9\textheight,keepaspectratio]{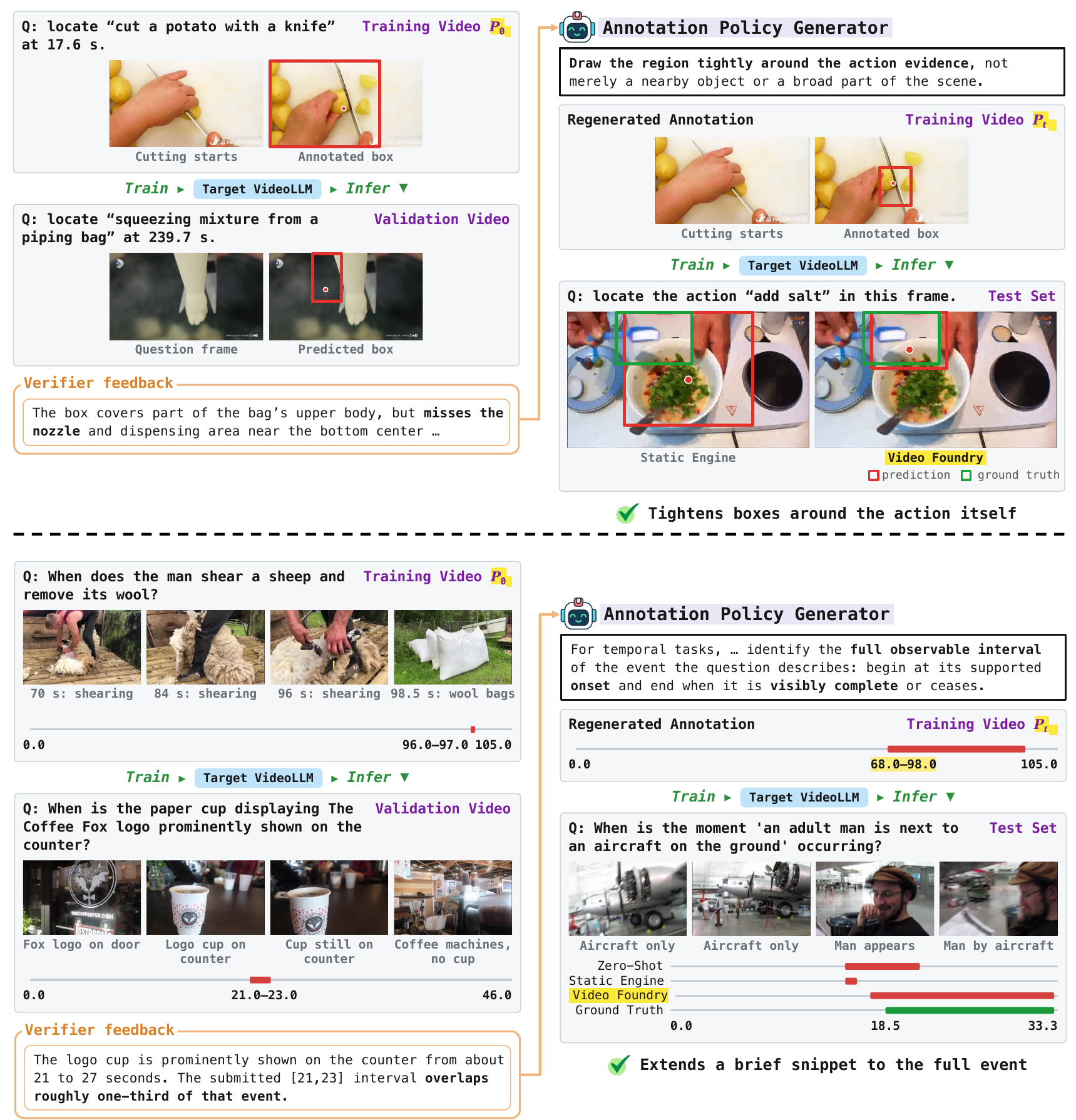}
    \caption{%
        \textbf{Annotation policy refinement.}
        The revisions clarify where an action takes place and when it starts and ends.%
    }
    \label{fig:supp-aqual1}
\end{figure*}
\clearpage

\begin{figure*}[p]
    \centering
    \includegraphics[width=\textwidth,height=0.9\textheight,keepaspectratio]{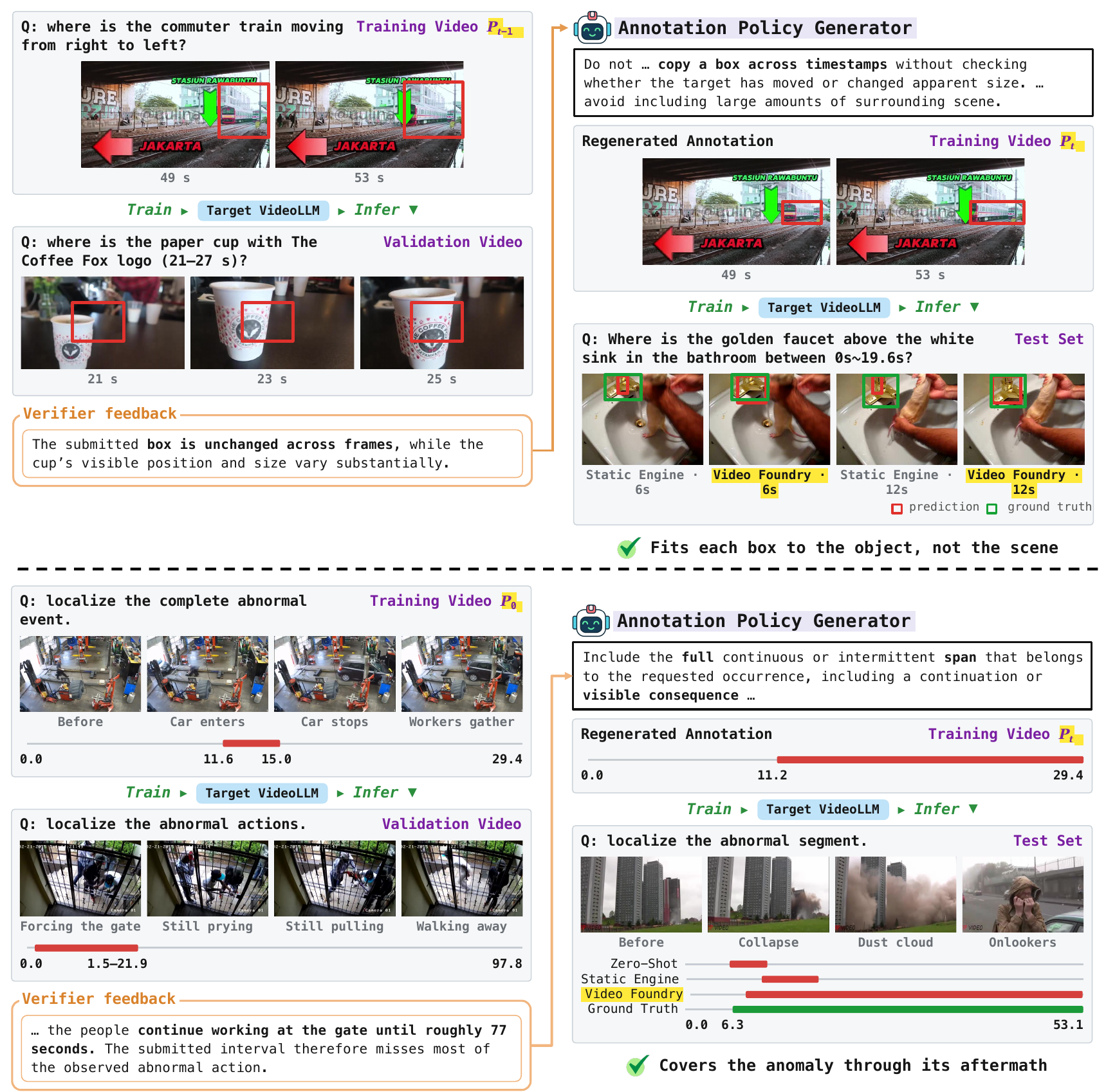}
    \caption{%
        \textbf{Annotation policy refinement.}
        The revised boxes follow the object across frames, and the marked interval
        includes the visible effects of an event.%
    }
    \label{fig:supp-aqual2}
\end{figure*}
\clearpage

\begin{figure*}[p]
    \centering
    \includegraphics[width=\textwidth,height=0.9\textheight,keepaspectratio]{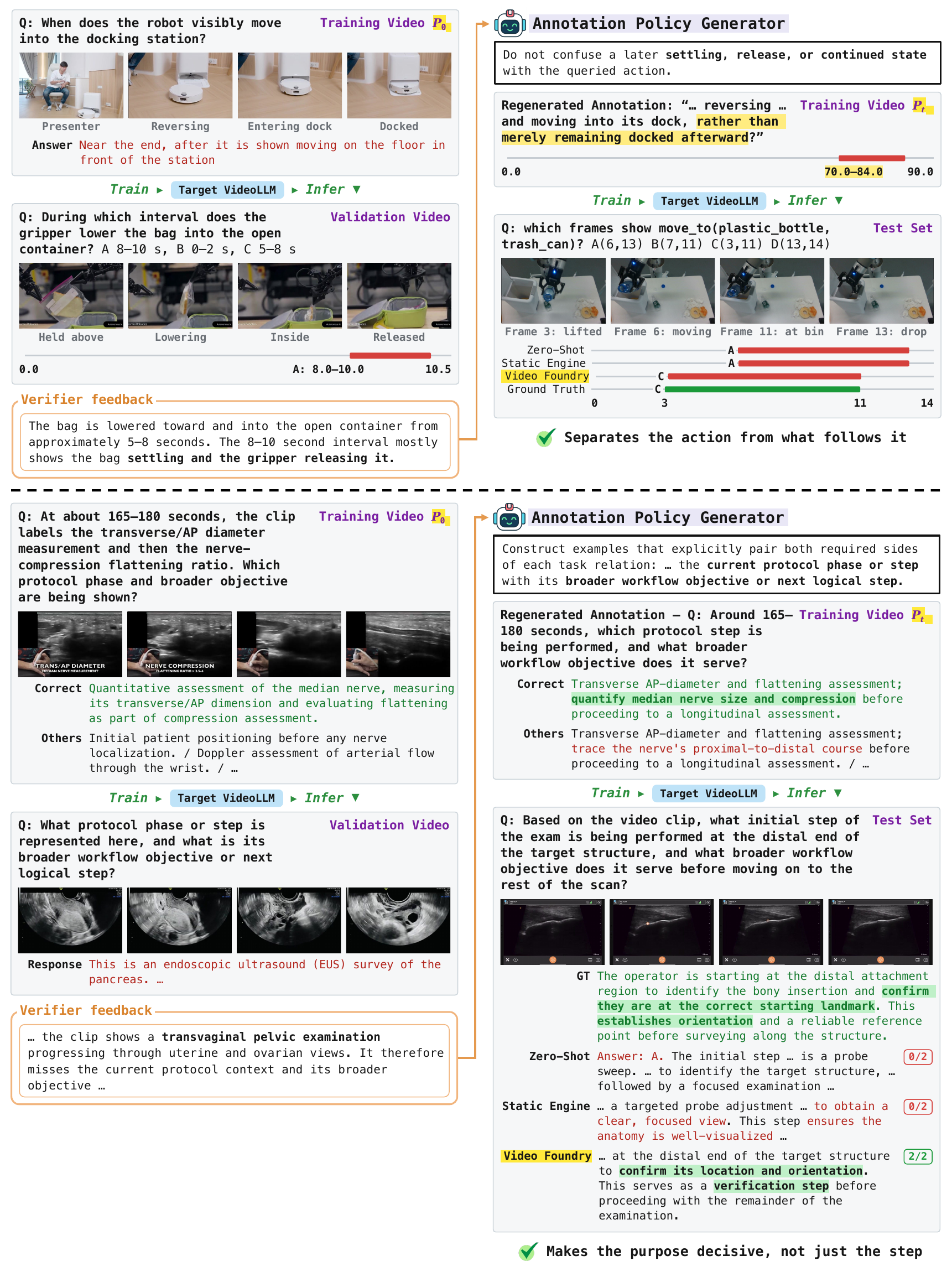}
    \caption{%
        \textbf{Annotation policy refinement.}
        The revised questions focus on when an action occurs and why a step is performed.%
    }
    \label{fig:supp-aqual3}
\end{figure*}
\clearpage

\begin{figure*}[p]
    \centering
    \includegraphics[width=\textwidth,height=0.9\textheight,keepaspectratio]{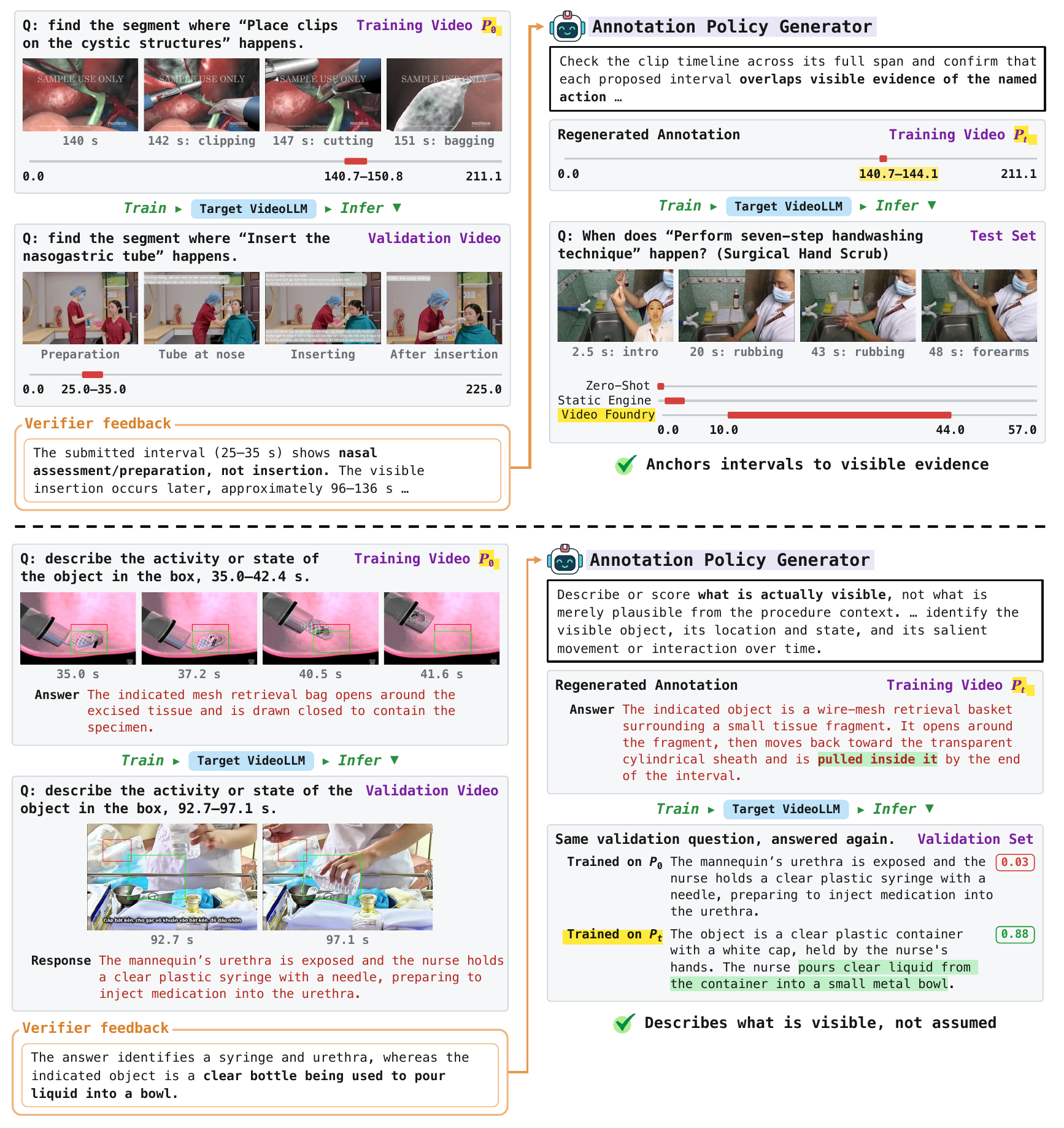}
    \caption{%
        \textbf{Annotation policy refinement.}
        The revised policy uses what the video shows to decide which moments to mark
        and what to describe.%
    }
    \label{fig:supp-aqual4}
\end{figure*}
\clearpage
\stopcontents[supplementary]

\end{document}